\documentclass{ieeeaccess}

\usepackage{cite}
\usepackage{amsmath,amssymb,amsfonts}
\usepackage{algorithmic}
\usepackage{graphicx}
\usepackage{textcomp}

\usepackage{booktabs}
\usepackage{multirow}
\usepackage{xcolor}
\usepackage{bm}
\usepackage{subcaption}
\usepackage{fvextra}
\usepackage[utf8]{inputenc}
\DeclareUnicodeCharacter{202A}{}

\usepackage{etoolbox}

\makeatletter

\renewcommand{\headerlogo}{}
\renewcommand{\headerlogoall}{}

\def\ps@preprint{%
    \def\@oddhead{}%
    \def\@evenhead{}%
    \def\@oddfoot{\hfil\normalfont\thepage\hfil}%
    \let\@evenfoot\@oddfoot
}

\let\ps@titlepage\ps@preprint
\let\ps@headings\ps@preprint

\patchcmd{\@maketitle}
    {{\vss\historyfont\@history\vss}\vspace*{2mm}\par}
    {}
    {}
    {\PackageWarning{preprint}{History patch failed}}

\patchcmd{\@maketitle}
    {Digital Object Identifier\space\@doi}
    {Preprint}
    {}
    {\PackageWarning{preprint}{DOI patch failed}}

\makeatother

\AtBeginDocument{\pagestyle{preprint}}

\colorlet{accessblue}{black}

\newcommand{\std}[1]{\ensuremath{\,\textcolor{gray}{\scriptstyle \pm\,#1}}}

\usepackage{url}

\DefineVerbatimEnvironment{Prompt}{Verbatim}{
  fontsize=\small,
  breaklines=true,
  breaksymbolleft={},
  frame=single,
  framerule=0.4pt,
  xleftmargin=0pt,
  xrightmargin=0pt
}

\makeatletter
\AtBeginDocument{\DeclareMathVersion{bold}
\SetSymbolFont{operators}{bold}{T1}{times}{b}{n}
\SetSymbolFont{NewLetters}{bold}{T1}{times}{b}{it}
\SetMathAlphabet{\mathrm}{bold}{T1}{times}{b}{n}
\SetMathAlphabet{\mathit}{bold}{T1}{times}{b}{it}
\SetMathAlphabet{\mathbf}{bold}{T1}{times}{b}{n}
\SetMathAlphabet{\mathtt}{bold}{OT1}{pcr}{b}{n}
\SetSymbolFont{symbols}{bold}{OMS}{cmsy}{b}{n}
\renewcommand\boldmath{\@nomath\boldmath\mathversion{bold}}}
\makeatother

\def\BibTeX{{\rm B\kern-.05em{\sc i\kern-.025em b}\kern-.08em
    T\kern-.1667em\lower.7ex\hbox{E}\kern-.125emX}}

\usepackage{hyperref}
\definecolor{linkblue}{RGB}{0,80,150}
\hypersetup{
    colorlinks=true,
    linkcolor=linkblue,
    citecolor=linkblue,
    urlcolor=linkblue
}

\begin{document}
\history{Date of publication xxxx 00, 0000, date of current version xxxx 00, 0000.}
\doi{10.1109/ACCESS.2026.XXXXXXX}

\title{Long-Form Knowledge Graph-to-Text Generation}

\author{\uppercase{Elena Chistova},
\uppercase{Ilya Sochenkov}, AND
\uppercase{Ivan Smirnov}}

\markboth
{Elena Chistova \headeretal: Long-Form Knowledge Graph-to-Text Generation}
{Elena Chistova \headeretal: Long-Form Knowledge Graph-to-Text Generation}

\corresp{Corresponding author: Elena Chistova (e-mail: chistova@isa.ru).}

\begin{abstract}
Knowledge graph (KG)-to-text generation is commonly evaluated on sentence-level benchmarks, where large language models (LLMs) obtain strong reference-based scores. However, such evaluations provide limited evidence that long-form outputs remain faithful to larger input graphs. This work introduces LAGRANGE$_{\text{doc}}$ and WikiDocKG, two document-level KG-to-text benchmarks for evaluating grounded long-form generation. We compare prompting, fact-by-fact verbalization, factuality-guided reranking, and fine-tuning, and observe a consistent mismatch between reference similarity and graph-grounded factual consistency. Fine-tuning improves reference-based metrics, including BLEU, BERTScore, and BLEURT, but can decrease factual consistency when reference texts contain information unsupported by the input graph. By contrast, independent fact verbalization preserves strong local graph--text correspondence, while factuality-guided candidate selection improves estimated graph-fact coverage, often with lower reference-similarity scores. These results show that strong reference-based performance does not necessarily imply faithful graph verbalization at document scale. Together, the proposed benchmarks and findings motivate evaluation protocols that jointly assess reference similarity and factual consistency with respect to the input graph.
\end{abstract}


\titlepgskip=-21pt
\maketitle

\section{Introduction}

Knowledge graphs (KGs) represent information as structured collections of entities and their relationships. KG-to-text generation aims to express this information in coherent natural language, facilitating knowledge exploration, summarization, and accessibility. While verbalizing small sets of facts typically requires generating only one or a few sentences, producing longer descriptions from larger graphs introduces additional challenges in organizing information and maintaining factual faithfulness to the source graph.

Previous work has primarily studied general-knowledge sentence-level generation, where the input consists of a small set of triples and the output is one or a few sentences. In this setting, systems are commonly evaluated using reference-based metrics, including lexical overlap and semantic similarity metrics such as BERTScore and BLEURT \cite{marcheggiani-perez-beltrachini-2018-deep,koncel-kedziorski-etal-2019-text,moryossef-etal-2019-step,nan-etal-2021-dart,kasner-dusek-2022-neural,yang-etal-2020-improving-text,ke-etal-2021-jointgt,zhao-etal-2023-structure,yuan-farber-2024-grasame,zhao-etal-2024-exploring}. However, these metrics compare a system output to a reference text and provide limited evidence that it is factually supported by the input graph. This limitation becomes more prominent in document-level KG-to-text generation, which requires selecting facts from a larger graph, ordering them across sentences, aggregating related information, and maintaining factual consistency throughout the document. These requirements increase the risk of hallucinated claims and omitted input facts. They also complicate evaluation, as reference-based metrics used on sentence-level benchmarks may overlook factual consistency in long-form outputs.

This work investigates document-level KG-to-text generation by jointly evaluating reference similarity and factual consistency with respect to the input graph. Experiments are conducted on four Wikipedia-derived general-knowledge datasets spanning different graph sizes and levels of complexity. To support document-level evaluation, we introduce LAGRANGE$_{\text{doc}}$ and \text{WikiDocKG}, two benchmarks that pair larger knowledge graphs with long-form textual targets. Their median target lengths are 3 and 14 sentences, respectively. In comparison, the standard general-knowledge KG-to-text benchmarks WebNLG~\cite{gardent-etal-2017-creating,castro-ferreira-etal-2020-2020} and LAGRANGE~\cite{mousavi-etal-2024-construction} are predominantly sentence-level: WebNLG has a median reference length of one sentence, whereas LAGRANGE consists of single-sentence instances.

We compare several LLM-based generation strategies, including direct and chain-of-thought prompting over the complete graph, fact-by-fact verbalization followed by document composition, and QLoRA-based parameter-efficient fine-tuning. We also introduce FactSpotter-Guided Consistency (\text{FGC}), an inference-time candidate-selection method that uses factual consistency estimates to select outputs that are better supported by the input KG.

The results reveal a systematic discrepancy between reference similarity and graph-grounded factual consistency. Higher reference-similarity scores can coincide with weaker graph alignment, particularly when reference texts contain information that is absent from or only partially represented in the input graph. Conversely, fact-by-fact verbalization and \text{FGC} generally improve graph faithfulness without consistently improving reference similarity. These findings demonstrate the need for document-level KG-to-text evaluation protocols that jointly assess reference similarity, linguistic quality, and factual consistency with respect to the source graph.

The main contributions are summarized as follows:
\begin{itemize}
    \item We introduce LAGRANGE$_{\text{doc}}$ and \text{WikiDocKG}, two document-level KG-to-text benchmarks with substantially larger graph inputs than conventional sentence-level datasets.

    \item We systematically evaluate direct and chain-of-thought prompting, fact-by-fact generation, factuality-guided candidate selection, and QLoRA fine-tuning across sentence- and document-level KG-to-text benchmarks.

    \item We demonstrate that improvements in reference-based metrics do not necessarily correspond to stronger graph-grounded factual consistency, motivating evaluation based on both reference similarity and source-graph faithfulness.
\end{itemize}

The remainder of this paper is organized as follows. Section~\ref{sec:related_work} reviews related work on KG-to-text generation and evaluation. Section~\ref{sec:data} describes the datasets and the construction of LAGRANGE$_{\text{doc}}$ and \text{WikiDocKG}. Section~\ref{sec:methods} presents the evaluated generation methods, and Section~\ref{sec:experimental_setup} describes the experimental setup. Section~\ref{sec:results} reports and analyzes the experimental results. Finally, Section~\ref{sec:conclusion} concludes the paper and discusses its limitations.

\section{Related Work}
\label{sec:related_work}

Current KG-to-text benchmarks primarily target short-form realization or restricted graph domains. General-knowledge benchmarks such as WebNLG~\cite{gardent-etal-2017-creating,castro-ferreira-etal-2020-2020} and DART~\cite{nan-etal-2021-dart} pair compact structured inputs with sentence-level verbalizations. Domain-specific resources address more specialized settings. For example, AGENDA~\cite{koncel-kedziorski-etal-2019-text} targets scientific abstract generation but uses a restricted predicate vocabulary and provides incomplete coverage of the target text. WikiGraphs~\cite{wang-etal-2021-wikigraphs} provides large-scale alignment between Freebase~\cite{bollacker2008freebase} subgraphs and Wikipedia articles, but does not provide explicit triple-to-text alignments. EventNarrative~\cite{colas2021eventnarrative} is a large event-centered resource whose graphs are restricted to event entities mentioned in the associated text. LAGRANGE~\cite{mousavi-etal-2024-construction} provides large-scale graph--text alignment using cyclic evaluation and alignment heuristics, but its instances remain sentence-level. Beyond KG-to-text benchmarks, Wiseman et al.~\cite{wiseman-etal-2017-challenges} and Puduppully et al.~\cite{puduppully2019planning} investigated document-level generation from structured records, addressing challenges in content selection, planning, and factual realization. However, their work focuses on domain-specific tabular records rather than general-domain knowledge graphs with diverse entity relations. Consequently, existing benchmarks provide limited support for evaluating document-level generation from large, general-domain KGs with explicitly aligned multi-sentence targets, a gap addressed by the datasets introduced in this work.

KG-to-text generation has progressed from sequence-based realization toward architectures that explicitly model graph structure and content organization. Early neural approaches commonly linearized triples and applied sequence-to-sequence models, while graph-aware encoders sought to preserve input topology. Marcheggiani and Perez-Beltrachini~\cite{marcheggiani-perez-beltrachini-2018-deep} used graph convolutional networks to encode structured inputs directly, and Koncel-Kedziorski et al.~\cite{koncel-kedziorski-etal-2019-text} employed graph attention over the input graph. Subsequent work combined local and global graph contexts~\cite{ribeiro-etal-2020-modeling}, jointly modeled graph and sequential representations~\cite{zhao-etal-2020-bridging}, and introduced objectives for enforcing structural information~\cite{song-etal-2020-structural}.
Closely related work separates content planning from surface realization. Moryossef et al.~\cite{moryossef-etal-2019-step} showed that explicitly ordering and structuring input facts before realization can improve adequacy and controllability. The $\mathcal{P}^{2}$ framework~\cite{guo-etal-2020-2} combines a relational graph convolutional planner with a pretrained sequence-to-sequence generator, while other methods select among alternative graph linearizations before generation~\cite{kertkeidkachorn-takamura-2020-text}. Later approaches jointly learn graph ordering with syntactic and semantic consistency constraints~\cite{liu-etal-2022-syntax} or rearrange generated factoids rather than input triples~\cite{kasner-dusek-2022-neural}. Together, these studies establish ordering, aggregation, and discourse organization as important components of generation from increasingly complex graphs.

The adoption of pretrained language models shifted attention toward combining strong surface realization with structure-aware representations and objectives. Yang et al.~\cite{yang-etal-2020-improving-text} improved pretrained text-to-text models through structure-aware input organization, learned ordering, and additional KG-to-text pretraining. KGPT~\cite{chen-etal-2020-kgpt} used pretraining on a large knowledge-grounded text corpus collected from the web, while other work introduced graph-aware objectives~\cite{hoyle-etal-2021-promoting} or relation-aware representations for few-shot adaptation~\cite{li-etal-2021-shot-knowledge}. JointGT~\cite{ke-etal-2021-jointgt} jointly learned graph and text representations through structure-aware aggregation and graph--text pretraining objectives, whereas GAP~\cite{colas-etal-2022-gap} incorporated node-neighborhood attention and relation-type information into a pretrained language-model architecture. These approaches show that pretrained language representations reduce the burden of surface realization while retaining explicit mechanisms for representing graph structure and graph--text correspondence.

More recently, general-purpose LLMs have been evaluated for KG-to-text generation under prompting and instruction-based settings. Zero-shot studies of ChatGPT-based models showed that fluent verbalizations can nevertheless contain relational errors and unsupported information~\cite{yuan-faerber-2023-evaluating,axelsson-skantze-2023-using}. Du et al.~\cite{du-etal-2024-bi} addressed this problem through multi-granularity generation, conditioning sentence-level realizations on subsets of triples and complementing generation with backward relation extraction. He et al.~\cite{he-etal-2025-evaluating-improving} systematically studied zero- and few-shot prompting, graph linearization, example selection, and model scaling, reporting decreasing performance as graph complexity increased. They also introduced PlanGTG, a synthetic instruction-tuning dataset with explicit triple reordering and attribution annotations, focusing on relatively small graphs (up to 10 triples). These findings suggest that stronger language modeling alone does not eliminate the difficulties of selecting, organizing, and faithfully realizing structured evidence, particularly as input graphs become larger.

KG-to-text generation is commonly evaluated using reference-based metrics such as BLEU, METEOR, chrF++, TER, and BERTScore~\cite{gardent-etal-2017-creating,castro-ferreira-etal-2020-2020}. However, similarity to a reference text does not necessarily indicate whether the generated content is supported by the input graph. Dhingra et al.~\cite{dhingra-etal-2019-handling} demonstrated that reference-based evaluation can be misleading when reference texts contain information absent from the structured input. Filippova~\cite{filippova-2020-controlled} investigated the generation of unsupported content when learning from noisy data and demonstrated that conditioning generation on estimates of source--target mismatch can improve factual faithfulness while preserving information coverage. 

Previous studies have therefore examined semantic adequacy, factual correctness, data coverage, and faithfulness alongside linguistic quality~\cite{dusek-kasner-2020-evaluating,thomson-reiter-2020-gold,iarosh-etal-2025-reducing}. For long-form generation, Min et al.~\cite{min-etal-2023-factscore} introduced FActScore, which evaluates factual precision by decomposing generated texts into atomic facts and assessing their support against a knowledge source. The authors also highlight the importance of factual recall as a complementary evaluation dimension. Recent multilingual evaluation research has further emphasized the importance of distinguishing factual additions and omissions, while reporting higher system-level correlations with human judgments for FactSpotter than for the proposed NLI-based metrics on English WebNLG 2020 data~\cite{martinez-etal-2025-semantic}.

Building on this work, we investigate how reference similarity and graph-grounded factual consistency relate to one another in document-level KG-to-text generation. We compare direct and chain-of-thought prompting, fact-by-fact generation, factuality-guided candidate selection, and parameter-efficient fine-tuning across datasets with varying graph sizes and target lengths. This experimental setting enables us to examine how generation strategies balance reference similarity and factual grounding as the complexity of the generation task increases.

\section{Data}
\label{sec:data}

\begin{figure*}[!hbtp]
    \centering
    \includegraphics[width=0.78\textwidth]{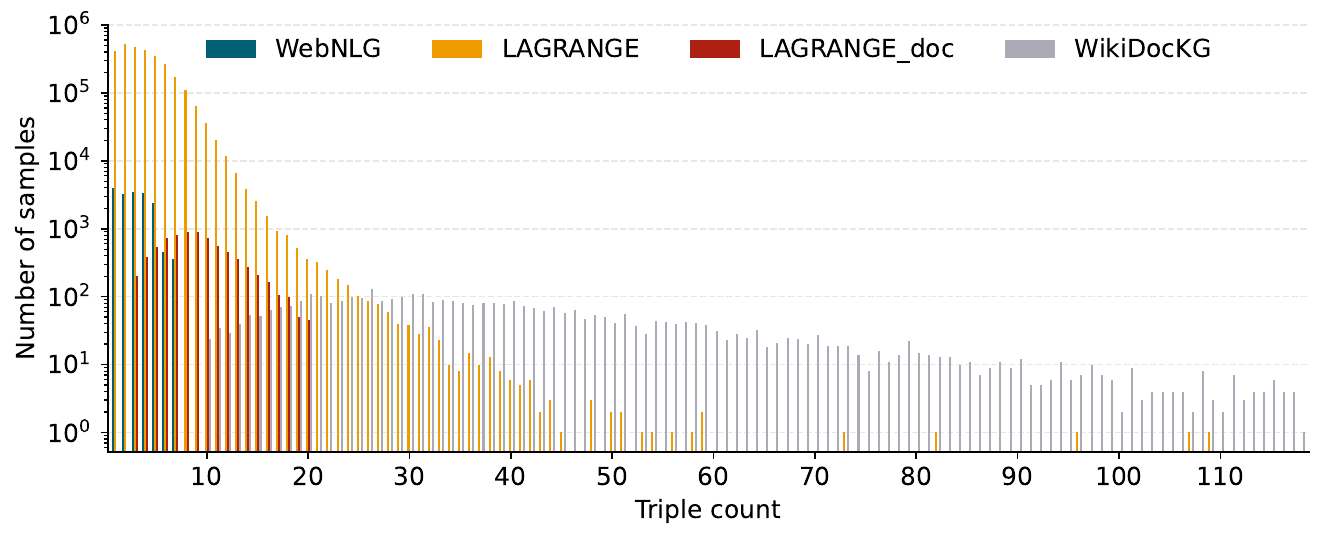}
    \caption{Distribution of graph complexity across KG-to-text datasets.}
    \label{fig:triple_counts}
\end{figure*}

We evaluate KG-to-text generation on four general-domain datasets spanning sentence- and document-level settings: WebNLG~\cite{castro-ferreira-etal-2020-2020}, LAGRANGE~\cite{mousavi-etal-2024-construction}, and two newly constructed datasets, LAGRANGE$_{\text{doc}}$ and \text{WikiDocKG}, designed to evaluate generation from larger graphs with multi-sentence targets. WebNLG contains graphs of 1--7 triples, with an average of 2.96 triples per instance, while LAGRANGE contains 4.02 triples per instance on average. Both datasets have a median target length of one sentence. In comparison, LAGRANGE$_{\text{doc}}$ contains 4--20 triples per graph and has a median target length of three sentences, whereas \text{WikiDocKG} contains substantially larger graphs with 10--120 triples and a median target length of 14 sentences. The four datasets therefore provide a progression from sentence-level verbalization of compact graphs to long-form generation from substantially larger structured inputs. Representative reference annotations from all four datasets are provided in Section~\ref{ssec:illustrations}, alongside the corresponding model generations.
Fig.~\ref{fig:triple_counts} illustrates the corresponding differences in graph size.

\subsection{WebNLG}
We use the English data from the WebNLG+ Challenge 2020 (WebNLG 3.0)~\cite{castro-ferreira-etal-2020-2020}. WebNLG is a widely used benchmark for data-to-text generation from RDF triples derived primarily from DBpedia~\cite{auer2007dbpedia}. Each input consists of a set of RDF triples paired with one or more human-authored verbalizations spanning multiple semantic categories. The 2020 data-to-text split contains 13,211 training, 1,667 development, and 1,779 test triple sets. Its human-authored references and compact input graphs make WebNLG a standard benchmark for evaluating KG-to-text generation. However, its predominantly sentence-level targets and relatively small graphs make it less suitable for evaluating long-form generation.

\subsection{LAGRANGE}
LAGRANGE is a large-scale, general-domain KG-to-text dataset that aligns Wikidata~\cite{vrandecic2014wikidata} triples with Wikipedia-derived sentences. Its construction uses heuristic filtering informed by cyclic evaluation to improve semantic correspondence between the structured and textual modalities~\cite{mousavi-etal-2024-construction}. Compared with earlier automatically constructed Wikipedia-based resources such as TeKGen~\cite{agarwal-etal-2021-knowledge} and T-REx~\cite{elsahar-etal-2018-rex}, LAGRANGE was specifically designed to improve KG--text equivalence while retaining large-scale coverage. The dataset contains more than 3 million sentence-level instances. We use LAGRANGE both as a large-scale automatically aligned counterpart to WebNLG and as the
source corpus for constructing a more conservatively filtered LAGRANGE$_{\text{doc}}$ benchmark.

\subsection{Constructing LAGRANGE$_{{doc}}$ from Sentence-Level Instances}

LAGRANGE frequently contains multiple sentence-level instances drawn from the opening paragraph of the same Wikipedia article. We leverage this structure to construct LAGRANGE$_{\text{doc}}$ by merging eligible instances from a common source article. In addition to extending sentence-level targets into multi-sentence documents, we apply conservative realignment and filtering to mitigate graph--text mismatches inherited from the noisy source corpus. Each document pairs the union of the retained triples with the corresponding sentences in their original order.

The construction process first resolves LAGRANGE source titles to their corresponding Wikipedia pages. Because the LAGRANGE triples do not provide explicit Wikidata identifiers that can be used for direct page resolution, candidate Wikipedia pages are retrieved through title-based search and ranked using sentence-level string similarity to the associated LAGRANGE text. The original LAGRANGE train/test assignment is preserved during document aggregation. We verified that no source Wikipedia articles are shared between the resulting training and test partitions.

LAGRANGE resolves some anaphoric expressions in the source text so that individual sentences remain interpretable in isolation. For document-level generation, however, we aim to recover the original discourse structure, including the referring expressions that connect neighboring sentences. We therefore realign the LAGRANGE annotations with the corresponding Wikipedia sentences and restore the original sentence form when a reliable match can be established.

Candidate sentences are first matched using normalized edit distance computed with \texttt{RapidFuzz} and are then validated using a multilingual mDeBERTa-based NLI model~\cite{laurer_less_2022}. A restoration is accepted only when the normalized edit distance is at most 15\% and the predicted contradiction probability is at most 30\%. Using both criteria reduces the risk of restoring a lexically similar Wikipedia sentence whose meaning differs from the LAGRANGE annotation. Otherwise, the original LAGRANGE-annotated sentence is retained. We also retain the original LAGRANGE form for the first sentence of each document.

We retain matched pages containing at least three annotated sentences, ensuring that the resulting examples represent genuinely multi-sentence generation. This stage preserves approximately 12\% of the original LAGRANGE data. We then apply graph-size filtering and retain only documents whose merged graphs contain 4--20 triples, thereby excluding both sparsely annotated examples and unusually large outliers. The resulting LAGRANGE$_{\text{doc}}$ dataset contains 7,465 documents (5,825 training documents and 1,640 test documents) aligned with 24,255 sentences and 68,447 knowledge triples, with a median of 9 triples per document.

\subsection{Constructing Long-Form {WikiDocKG}}

To extend document-level evaluation beyond the introductory paragraphs covered by LAGRANGE$_{\text{doc}}$, we construct \text{WikiDocKG}, a benchmark pairing longer Wikipedia texts with Wikidata-aligned knowledge graphs. We sample 4,200 Wikipedia pages containing at least four textual paragraphs from the March 2026 Wikipedia dump. To reduce potential overlap with model pretraining corpora, we restrict the dataset to pages created after February 1, 2026, according to Wikipedia page-creation logs. We also release the construction pipeline, allowing updated versions of the benchmark to be generated from future Wikipedia dumps using correspondingly later temporal cutoffs. This supports periodic benchmark renewal as newer models are released, reducing the risk of test-set contamination while preserving a consistent construction protocol.

We construct document-level knowledge graphs using Wikontic~\cite{chepurova-etal-2026-wikontic}, a Wikidata-aligned, ontology-aware KG extraction framework, with GPT-5.1 as the LLM backbone. To accommodate long-form inputs while preserving sentence boundaries, we adapt the original segmentation procedure: articles are split at sentence boundaries into chunks of at most 3,500 characters. The complete extraction configuration and adapted segmentation procedure are provided in the publicly released dataset construction pipeline. Additional dataset diagnostics and ethical considerations are presented in Appendix~\ref{app:wikidockg}. After graph extraction and initial filtering, the dataset contains 4,089 documents with 10--120 triples per graph (median: 35) and 3--50 sentences per document (median: 15).

We further improve graph--text consistency through constrained sentence filtering. Sentences are first ranked according to their lexical overlap with the predicates and objects appearing in the extracted graph. We then greedily evaluate candidate sentence removals using FactSpotter~\cite{zhang-etal-2023-factspotter}. For each candidate removal, we compare the set of graph triples judged to be supported by the document before and after deletion. A sentence is removed only when its deletion leaves these per-triple entailment decisions unchanged. This procedure removes redundant or weakly grounded textual content while preserving the graph information supported by the document. We randomly select 500 documents for the test set and use the remaining documents for training. The resulting train and test partitions exhibit comparable topic, document-length, and graph-size distributions; detailed split diagnostics are provided in Appendix~\ref{app:test_split_diagnostics}.

\subsection{Comparative Dataset Analysis}

The four datasets differ substantially in graph size and relation diversity. As shown in Fig.~\ref{fig:triple_counts}, WebNLG contains only compact graphs with 1--5 triples, whereas LAGRANGE exhibits a longer tail toward larger graphs despite its sentence-level targets, partly reflecting noise in its graph--text alignments. LAGRANGE$_{\text{doc}}$ combines document-level aggregation with conservative filtering to yield a more constrained graph-size distribution, while \text{WikiDocKG} extends evaluation to substantially larger graphs with multi-sentence targets.

\begin{figure}[!htbp]
    \centering
    \begin{subfigure}{\linewidth}
        \centering
        \includegraphics[width=0.9\linewidth]{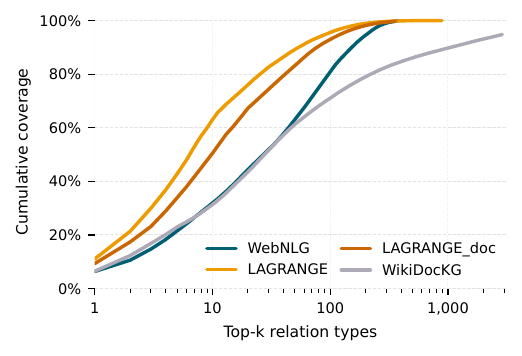}
        \caption{Relation concentration.}
    \end{subfigure}
    \hfill
    \begin{subfigure}{\linewidth}
        \centering
        \includegraphics[width=0.9\linewidth]{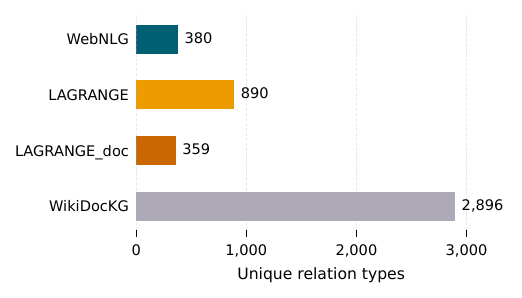}
        \caption{Relation vocabulary size.}
    \end{subfigure}
    \caption{Distribution of the predicates appearing at least three times in the corresponding dataset.}
    \label{fig:relation_distribution}
\end{figure}

Fig.~\ref{fig:relation_distribution} reveals complementary differences in relation diversity. LAGRANGE contains 890 relation types occurring at least three times, but its steep cumulative-coverage curve indicates that relation occurrences are strongly concentrated among a comparatively small set of frequent predicates. LAGRANGE$_{\text{doc}}$ has a smaller relation vocabulary (359 types), consistent with its more conservative alignment and filtering, while exhibiting a less concentrated frequency profile than its source corpus. 

\text{WikiDocKG} differs most clearly from the other benchmarks, containing 2,896 relation types occurring at least three times and a substantially heavier tail. Thus, it combines larger input graphs with broader and less concentrated relational coverage, requiring models to generalize across many comparatively infrequent relations rather than primarily repeatedly realizing a small set of common predicates.

\section{Methods}
\label{sec:methods}

We evaluate approaches that differ in how they incorporate graph evidence into generation.  We first consider \textbf{Direct} and \textbf{Chain-of-Thought (CoT)} prompting to determine whether off-the-shelf LLMs can perform document-level KG-to-text generation without task-specific adaptation.  We then study two inference-time approaches designed to improve grounding: \textbf{Fact-by-Fact generation (FBF)}, which separates fact realization from discourse aggregation, and \textbf{FactSpotter-Guided Consistency (FGC)}, which selects among complete candidate generations using a graph-grounded factuality score. Finally, we evaluate parameter-efficient fine-tuning using QLoRA.

\subsection{Prompting Baselines}
\label{sec:prompting}

We evaluate \textbf{Direct} and \textbf{Chain-of-Thought (CoT)} prompting~\cite{cot} in both zero-shot and few-shot settings. 
Direct prompting asks the model to verbalize the input graph directly, whereas CoT prompting elicits intermediate reasoning before producing the final response. 
For evaluation, only the final generated text is retained; intermediate reasoning, when present, is excluded.
These settings provide a baseline for assessing how effectively general-purpose LLMs can perform document-level KG-to-text generation without task-specific parameter updates or explicit factuality control.

\subsection{Fact-by-Fact Generation}
\label{sec:fbf}

Our first evidence-aware method, \textbf{Fact-by-Fact generation (FBF)}, decomposes document generation into two stages: fact realization and discourse aggregation.

In the first stage, each knowledge-graph triple is independently verbalized as a simple factual sentence using a constrained prompt designed to preserve all entities and relations. 
This decomposition limits the amount of graph information that must be grounded in any individual generation step and provides direct control over realization of the input facts.

In the second stage, the resulting factual sentences are aggregated and passed to a language model for discourse naturalization. 
The model produces a fluent document by reducing redundancy and introducing appropriate referring expressions.  
FBF therefore separates content realization from surface fluency and provides explicit control over both omission and unsupported addition of facts.

The approach is conceptually related to two-stage data-to-text generation methods such as those of Moryossef et al.~\cite{moryossef-etal-2019-step} and Kasner and Du\v{s}ek~\cite{kasner-dusek-2022-neural}. 
Unlike these approaches, which rely on trainable components or explicit content-planning mechanisms, both stages of our FBF baseline are implemented entirely through LLM prompting.

\subsection{FactSpotter-Guided Consistency}
\label{sec:fgc}

While FBF constrains generation through explicit two-step decomposition, our second evidence-aware strategy instead operates at the candidate-selection stage. We introduce \textbf{FactSpotter-Guided Consistency (FGC)} as a post-hoc reranking method that selects the most graph-consistent output from a set of complete candidate generations.

Given an input graph $G$, we generate $n$ complete candidate outputs under the same prompting configuration. 
For each candidate $y_i$, we compute its FactSpotter~\cite{zhang-etal-2023-factspotter} score with respect to $G$ and select the highest-scoring candidate:
\begin{equation}
    y^{*}
    =
    \arg\max_{y_i \in \mathcal{Y}}
    \operatorname{FactSpotter}(G,y_i),
\end{equation}
where $\mathcal{Y}=\{y_1,\ldots,y_n\}$ denotes the candidate set. 
We use $n=5$ in all experiments.

FGC does not modify candidate generation; instead, it applies factuality guidance post hoc to complete outputs. Like consensus-based selection, Self-Consistency~\cite{wang2023selfconsistency2}, and minimum Bayes risk decoding~\cite{freitag-etal-2022-high}, FGC selects among multiple generations. However, it uses graph-grounded factual consistency rather than answer frequency, surface similarity, or learned utility as its selection criterion.

A related approach is presented by Zhang et al.~\cite{zhang-etal-2023-factspotter}, who integrate FactSpotter directly into token-level decoding to improve graph-to-text generation. Their method evaluates partially generated sequences during beam search and adjusts next-token scores based on FactSpotter estimates, thereby influencing successive decoding decisions. FGC, in contrast, performs bounded post-hoc selection among complete generations without intervening in token-level decoding. The decoding-time approach of Zhang et al. depends on access to token-level probabilities and beam states, as well as repeated scoring of partial generations. These requirements limit its applicability to black-box API models and necessitate backend-specific decoding modifications for open-weight models. By avoiding such dependencies, FGC supports a consistent, model-agnostic inference procedure across heterogeneous model families.

Because FactSpotter serves as both FGC's selection criterion and one of our reported factuality metrics, improvements in the FactSpotter score alone cannot be regarded as independent evidence of improved factual consistency. We therefore evaluate FGC using the full set of factuality and generation metrics reported in Section~\ref{sec:results}.

\subsection{Parameter-Efficient Fine-Tuning}
\label{sec:qlora}

In addition to inference-time methods, we evaluate whether task-specific adaptation improves document-level KG-to-text generation. We use \textbf{QLoRA}~\cite{dettmers2023qlora}, which combines Low-Rank Adaptation (LoRA)~\cite{hu2021loralowrankadaptationlarge} with 4-bit quantization, and fine-tune the models on the training split of each dataset. This setting enables comparison between prompting-based methods, evidence-aware inference, and direct task-specific optimization while limiting the computational cost of fine-tuning. Full hyperparameter settings are provided in Appendix~\ref{appendix:hyperparameters}.

\section{Experimental Setup}
\label{sec:experimental_setup}

We describe the evaluated models, dataset subsampling procedure, supervised graph-aware baseline, and evaluation metrics. Together, these components establish a consistent experimental framework for comparing KG-to-text generation strategies across datasets and model scales.

\subsection{Models}

We evaluate three open-weight models spanning different parameter scales---\texttt{Qwen3.5-9B} and \texttt{Qwen3.5-27B}~\cite{qwen3.5}, and \texttt{Llama-3.3-70B-Instruct}~\cite{llama2024herd,meta2024llama33}---alongside the proprietary \texttt{GPT-5.1} model~\cite{openai2025gpt51}. 

For the open-weight LLMs, each experimental configuration is evaluated over three independent runs at temperature 0.7, and we report the mean and standard deviation. For GPT-5.1, we use a single evaluation run at temperature 0 to limit decoding variability and API costs, with an exception for FGC candidate sampling. For GPT-5.1, FGC selects among the baseline output generated at temperature 0 and four additional candidates sampled at temperature 0.7. For QLoRA, each of the three independent runs includes
a separate fine-tuning procedure followed by evaluation of the resulting model.

Long-form fine-tuning becomes computationally demanding at the largest model scale. In particular, QLoRA fine-tuning of \texttt{Llama-3.3-70B-Instruct} on long-form datasets could not be completed reliably within the available 2$\times$40\,GB GPU memory. We therefore omit this model--dataset configuration from the corresponding results.

\subsection{Diversity-Aware Subset Construction}
\label{sec:subsampling}

Training and evaluating KG-to-text models at scale is computationally expensive, particularly with parameter-efficient fine-tuning and proprietary LLM APIs. Recent work has shown that large NLP benchmarks may contain substantial redundancy and that carefully selected subsets can reduce evaluation costs while preserving diversity \cite{li-xiong-2025-towards,wang2026EssenceBench}. We therefore construct fixed diversity-aware subsets using stratified semantic clustering.

To account for differences in graph complexity, we first partition each split into buckets according to the number of graph nodes and allocate the target subset size across buckets proportionally to their frequency in the original split. Within each bucket, we encode the reference verbalizations using the pretrained \texttt{nomic-ai/nomic-embed-text-v1.5} sentence embedding model and apply $k$-means clustering in the resulting semantic space. The number of clusters is set to the number of samples allocated to the corresponding bucket, and one instance is sampled from each cluster. This procedure combines stratification by graph complexity with semantic diversification of the selected examples.

For training, we subsample only LAGRANGE, whose training split is substantially larger than those of the other datasets. We select 50,000 LAGRANGE training instances and retain the full training splits of WebNLG, LAGRANGE$_{\text{doc}}$, and \text{WikiDocKG}.

For evaluation, we use a fixed set of 500 test instances per dataset. For test sets containing more than 500 instances, the same stratified clustering procedure is used to construct the evaluation subset. \text{WikiDocKG} already contains 500 test documents, and its complete test split is therefore retained. All models and methods are evaluated on the same fixed subset for a given dataset. We fix all random seeds and release the selected split-relative indices together with the experimental code.

\subsection{Supervised Graph-Aware Baseline}

We include GAP~\cite{colas-etal-2022-gap} as a strong supervised graph-aware KG-to-text baseline. GAP augments a pretrained encoder--decoder language model with graph-aware attention that incorporates local graph topology through neighborhood-based masking and connection-type information. We initialize GAP from \texttt{facebook/bart-base}, following the backbone used in the original  framework, and train a separate model on the training data of each dataset. Our implementation follows the layer-level graph-aware aggregation of the original architecture while adapting it to the current Hugging Face BART implementation. Complete training and decoding hyperparameters are provided in Appendix~\ref{appendix:hyperparameters}.

\subsection{Metrics}
\label{sec:metrics}

We evaluate generated texts using complementary metrics for reference similarity and factual consistency. Corpus-level (micro-averaged)
\textbf{BLEU}~\cite{papineni-etal-2002-bleu} measures modified $n$-gram overlap with the reference and applies a brevity penalty to discourage excessively short outputs. All remaining metrics are computed at the instance level and macro-averaged across the evaluation set.

For semantic similarity to the reference, we report \textbf{BERTScore}~\cite{bert-score}, which aligns contextualized token representations using cosine similarity and reports the resulting F1 score, and \textbf{BLEURT}~\cite{sellam-etal-2020-bleurt}, a learned BERT-based evaluation metric pretrained using synthetic perturbations and subsequently trained to predict human judgments.

We additionally evaluate factual consistency using two complementary metrics. \textbf{AlignScore}~\cite{zha-etal-2023-alignscore} measures information alignment between the generated text and input graph using a learned alignment function trained across multiple natural language understanding tasks. We use the \texttt{AlignScore-large} checkpoint, which is based on RoBERTa-large. \textbf{FactSpotter} ~\cite{zhang-etal-2023-factspotter} evaluates graph-grounded support by estimating the proportion of graph facts recognized as expressed in the generated text. We use the publicly released \texttt{FactSpotter-DeBERTaV3-Base} checkpoint. Higher values indicate better performance for all reported metrics.

To summarize the heterogeneous metrics, we additionally report an \textbf{Avg} score. For each metric $m$, we apply min--max normalization to its raw score $x_m$:
\begin{equation}
    \tilde{x}_m =
    \frac{x_m - x_m^{\min}}
         {x_m^{\max} - x_m^{\min}},
\end{equation}
where $x_m^{\min}$ and $x_m^{\max}$ are fixed metric-specific normalization bounds selected based on the empirically observed score ranges and applied consistently across all experimental configurations. The normalization bounds are reported in Appendix~\ref{app:metrics_normalization}. 
We then compute the aggregate score:
\begin{equation}
    \operatorname{Avg}
    =
    \frac{100}{|\mathcal{M}|}
    \sum_{m \in \mathcal{M}} \tilde{x}_m ,
\end{equation}
where $\mathcal{M}$ denotes the set of reported metrics. The resulting score lies in $[0,100]$.

To support reproducible multi-metric evaluation, we release a containerized evaluation API that provides a unified interface to all reference-based and graph-grounded metrics used in this study. The implementation is available at \url{https://github.com/tchewik/kg-metrics-api}.

\section{Results}
\label{sec:results}

We first evaluate all methods using \texttt{Qwen3.5-9B} across the four datasets (Tables~\ref{tab:qwen9b-webnlg}--\ref{tab:qwen9b-wikidockg}) to compare their performance at a fixed model scale. We then summarize the results across all evaluated models by reporting the highest-scoring configurations within each method family (Table~\ref{tab:main_results}). The reported metrics assess three complementary dimensions: lexical overlap (BLEU), reference-based semantic similarity (BERTScore and BLEURT), and factual consistency (AlignScore and FactSpotter).

\begin{table*}[!htbp]
\centering
\small
\begin{tabular}{@{}llcccccc@{}}
\toprule
\multirow{2}{*}{\bfseries Method} &
\multirow{2}{*}{\bfseries Setting} &
\multicolumn{1}{c}{\bfseries Lexical} &
\multicolumn{2}{c}{\bfseries Semantic Similarity} &
\multicolumn{2}{c}{\bfseries Factual Consistency} &
\multirow{2}{*}{\bfseries Avg} \\
\cmidrule(lr){3-3}
\cmidrule(lr){4-5}
\cmidrule(lr){6-7}
& & \bfseries BLEU &
\bfseries BERTScore &
\bfseries BLEURT &
\bfseries AlignScore &
\bfseries FactSpotter & \\
\midrule

GAP & BART-base & 29.38\std{0.15}  & 93.55\std{0.04}  & 73.77\std{0.12}  & 83.44\std{0.15}  & 83.12\std{0.43}  & 74.46\std{0.15} \\ \addlinespace[2pt]

\multirow{2}{*}{FBF}
& \underline{1\textsuperscript{st} stage} & 23.46\std{0.22}  & 92.57\std{0.01}  & 73.04\std{0.03}  & \textbf{96.41}\std{0.29}  & 97.06\std{0.22}  & \underline{78.32}\std{0.09}  \\
& 2\textsuperscript{nd} stage & 22.62\std{0.10}  & 92.64\std{0.03}  & 72.95\std{0.21}  & 91.93\std{0.57}  & 96.21\std{0.37}  & 77.17\std{0.07} \\
\addlinespace[4pt]

\multirow{4}{*}{Direct}
& 0-shot         & 28.04\std{0.43}  & 93.78\std{0.02}  & 76.48\std{0.09}  & 83.56\std{0.42}  & 97.00\std{0.13}  & 77.25\std{0.13} \\
& 0-shot + FGC   & 27.09\std{0.11}  & 93.66\std{0.03}  & 76.22\std{0.02}  & 83.62\std{0.38}  & 98.73\std{0.23}  & 77.42\std{0.03} \\
& 5-shot         & 29.75\std{0.49}  & 94.00\std{0.03}  & 76.65\std{0.10}  & 89.21\std{0.52}  & 98.25\std{0.30}  & 79.10\std{0.07} \\
    & \underline{5-shot + FGC}   & 29.09\std{0.10}  & 93.96\std{0.05}  & 76.60\std{0.12}  & 90.74\std{0.37}  & \textbf{99.77}\std{0.03}  & \underline{79.63}\std{0.09} \\
\addlinespace[4pt]

\multirow{4}{*}{CoT}
& 0-shot         & 28.25\std{0.85}  & 93.70\std{0.09}  & 75.89\std{0.16}  & 88.19\std{0.23}  & 97.15\std{0.38}  & 78.13\std{0.12} \\
& 0-shot + FGC   & 27.37\std{0.69}  & 93.72\std{0.11}  & 76.12\std{0.22}  & 89.97\std{0.24}  & 99.45\std{0.23}  & 78.85\std{0.30} \\
& 5-shot         & 30.21\std{0.24}  & 94.08\std{0.06}  & 76.61\std{0.24}  & 91.10\std{0.46}  & 98.53\std{0.29}  & 79.61\std{0.25} \\
& \underline{5-shot + FGC}    & 28.43\std{1.34}  & 93.93\std{0.04}  & 76.44\std{0.09}  & 92.05\std{0.43}  & 99.77\std{0.04}  & \underline{79.83}\std{0.18} \\
\addlinespace[4pt]

\multirow{2}{*}{QLoRA}
& default                    & \textbf{32.64}\std{0.71}  & \textbf{94.32}\std{0.04}  & 77.02\std{0.17}  
    & 88.12\std{1.47}  & 96.32\std{0.33}  & 79.12\std{0.30} \\
& \underline{default + FGC}  &  32.58\std{0.63}  & \textbf{94.32}\std{0.04}  & \textbf{77.18}\std{0.18}  
    & 89.44\std{0.69}  & 99.17\std{0.30}  & \textbf{79.87}\std{0.06} \\

\bottomrule
\end{tabular}
\caption{Detailed results on WebNLG for Qwen3.5-9B. Values are mean
$\pm$ standard deviation over three runs. Bold denotes the best score
for each metric; underlining denotes the highest-Avg configuration
within each method family.}
\label{tab:qwen9b-webnlg}
\end{table*}

\begin{table*}[!htbp]
\centering
\small
\begin{tabular}{@{}llcccccc@{}}
\toprule
\multirow{2}{*}{\bfseries Method} &
\multirow{2}{*}{\bfseries Setting} &
\multicolumn{1}{c}{\bfseries Lexical} &
\multicolumn{2}{c}{\bfseries Semantic Similarity} &
\multicolumn{2}{c}{\bfseries Factual Consistency} &
\multirow{2}{*}{\bfseries Avg} \\
\cmidrule(lr){3-3}\cmidrule(lr){4-5}\cmidrule(lr){6-7}
& & \bfseries BLEU
& \bfseries BERTScore
& \bfseries BLEURT
& \bfseries AlignScore
& \bfseries FactSpotter & \\
\midrule

GAP & BART-base & 41.09\std{0.87}  & \textbf{94.37}\std{0.14}  & \textbf{69.44}\std{0.30}  & 42.97\std{1.56}  & 77.93\std{0.45}  & 68.52\std{0.28} \\  \addlinespace[2pt] 

\multirow{2}{*}{FBF}
& \underline{1\textsuperscript{st} stage} 
    & 11.18\std{0.04}  & 88.35\std{0.03}  & 58.44\std{0.04}  & \textbf{96.84}\std{0.09}  & 94.46\std{0.05}  & \underline{72.23}\std{0.03} \\
& 2\textsuperscript{nd} stage 
    & 12.38\std{0.13}  & 88.98\std{0.03}  & 58.35\std{0.11}  & 92.60\std{0.86}  & 91.75\std{0.51}  & 71.54\std{0.31}  \\
\addlinespace[4pt]

\multirow{4}{*}{Direct}
& 0-shot         & 23.02\std{0.25}  & 91.43\std{0.02}  & 64.08\std{0.20}  & 87.95\std{0.50}  & 85.48\std{0.20}  & 72.63\std{0.13} \\
& 0-shot + FGC   & 21.05\std{0.34}  & 91.13\std{0.03}  & 63.40\std{0.11}  & 88.08\std{0.29}  & 91.87\std{0.26}  & 73.55\std{0.04} \\
& 5-shot         & 26.50\std{2.62}  & 92.07\std{0.24}  & 65.17\std{0.48}  & 86.97\std{1.49}  & 84.68\std{0.97}  & 73.34\std{0.52} \\
& \underline{5-shot + FGC}   & 26.72\std{2.66}  & 91.86\std{0.32}  & 64.90\std{0.55}  & 87.44\std{1.48}  & 89.82\std{1.41}  & \textbf{74.21}\std{0.43} \\
\addlinespace[4pt]

\multirow{4}{*}{CoT}
& 0-shot         & 18.21\std{1.00}  & 90.88\std{0.06}  & 62.62\std{0.23}  & 91.47\std{0.69}  & 88.20\std{0.89}  & 72.92\std{0.31} \\
& \underline{0-shot + FGC}   & 13.96\std{0.69}  & 90.28\std{0.09}  & 61.52\std{0.38}  & 91.99\std{0.67}  & \textbf{94.71}\std{0.14}  & \underline{73.57}\std{0.23} \\
& 5-shot         & 16.39\std{3.39}  & 91.71\std{0.24}  & 64.40\std{0.31}  & 88.49\std{0.89}  & 84.96\std{0.26}  & 73.32\std{0.45} \\
& 5-shot + FGC   &  8.32\std{2.05}  & 90.54\std{0.48}  & 62.71\std{0.72}  & 85.69\std{1.46}  & 91.09\std{0.29}  & 72.63\std{0.69} \\
\addlinespace[4pt]

\multirow{2}{*}{QLoRA}
& default           & 40.30\std{0.86}  & 93.96\std{0.26}  & {68.69}\std{1.33}  & 32.32\std{2.66}  & 78.18\std{1.40}  & 65.59\std{1.01} \\
& \underline{default + FGC}     & \textbf{41.35}\std{0.98}  & 93.98\std{0.27}  & 68.67\std{1.25}  & 31.77\std{2.71}  & 83.88\std{1.54}  & \underline{66.65}\std{1.00} \\

\bottomrule
\end{tabular}
\caption{Detailed results for \texttt{Qwen3.5-9B} on LAGRANGE.
Values are mean $\pm$ standard deviation over three runs.}
\label{tab:qwen9b-lagrange}
\end{table*}

\subsection{Fact-by-fact generation preserves strong local alignment}
The first-stage FBF results provide a diagnostic baseline for explicit graph-fact realization, enabling the analysis of factual and metric-level changes introduced during subsequent discourse naturalization. Across datasets, independent triple verbalization consistently achieves high AlignScore and FactSpotter scores, indicating strong correspondence between individual knowledge graph facts and their textual realizations. The second-stage rewrite does not consistently improve semantic similarity and can substantially reduce factual-consistency scores, particularly AlignScore. These changes may reflect both genuine factual deviations and reduced explicitness of fact--text correspondences resulting from aggregation, paraphrasing, and coreference. Section~\ref{ssec:illustrations} examines representative examples of these effects.

\subsection{Inference-time grounding improves graph-fact coverage}

FactSpotter-Guided Consistency (FGC) improves graph-fact coverage through inference-time candidate selection without modifying the underlying language model. As expected, selecting candidates according to FactSpotter consistently increases the corresponding scores. Improvements are also frequently observed in AlignScore, which is not involved in candidate selection, providing additional cross-metric evidence of improved factual alignment. However, these improvements are not universal, and occasional AlignScore decreases may partly reflect the metric's sensitivity to discourse transformations, including aggregation, coreference, and factual inferences. Such effects are further examined through illustrative FBF examples in Section~\ref{ssec:illustrations}. Overall, these findings demonstrate that an existing factuality estimator can be effectively incorporated into an inference-time selection procedure to improve graph-grounded generation across different model configurations.

\begin{table*}[!htbp]
\centering
\small
\begin{tabular}{@{}llcccccc@{}}
\toprule
\multirow{2}{*}{\bfseries Method} &
\multirow{2}{*}{\bfseries Setting} &
\multicolumn{1}{c}{\bfseries Lexical} &
\multicolumn{2}{c}{\bfseries Semantic Similarity} &
\multicolumn{2}{c}{\bfseries Factual Consistency} &
\multirow{2}{*}{\bfseries Avg} \\
\cmidrule(lr){3-3}\cmidrule(lr){4-5}\cmidrule(lr){6-7}
& & \bfseries BLEU
& \bfseries BERTScore
& \bfseries BLEURT
& \bfseries AlignScore
& \bfseries FactSpotter & \\
\midrule

GAP & BART-base & 23.85\std{0.30}  & 91.36\std{0.12}  & 55.58\std{0.37}  & 37.84\std{0.44}  & 71.12\std{0.61}  & 60.56\std{0.20} \\ \addlinespace[2pt] 

\multirow{2}{*}{FBF}
& \underline{1\textsuperscript{st} stage} & 12.24\std{0.01}  
	& 86.76\std{0.02}  & 49.98\std{0.07}  
	& \textbf{95.59}\std{0.03}  & \textbf{92.17}\std{0.48}  & \underline{70.00}\std{0.11} \\
& 2\textsuperscript{nd} stage & 11.87\std{0.16}  
	& 87.00\std{0.02}  & 49.03\std{0.10}  
	& 89.83\std{0.59}  & 89.77\std{0.25}  & 68.36\std{0.12} \\
\addlinespace[4pt]

\multirow{4}{*}{Direct}
& 0-shot         & 16.54\std{0.13}  
	& 90.29\std{0.04}  & 55.63\std{0.08}  
	& 85.02\std{0.27}  & 84.21\std{0.39}  & 69.90\std{0.13}  \\
& \underline{0-shot + FGC}   & 17.14\std{0.16}  
	& 90.05\std{0.02}  & 55.21\std{0.05}  & 85.64\std{0.20}  
	& 91.18\std{0.05}  & \underline{71.27}\std{0.04} \\
& 5-shot         & 17.51\std{0.37}  
	& 90.90\std{0.03}  & 56.65\std{0.02}  
	& 79.53\std{1.36}  & 82.50\std{0.31}  & 69.30\std{0.29} \\
& 5-shot + FGC   & 18.47\std{0.46}  
	& 90.73\std{0.05}  & 56.48\std{0.03}  
	& 81.50\std{1.21}  & 88.73\std{0.77}  & 70.89\std{0.34} \\
\addlinespace[4pt]

\multirow{4}{*}{CoT}
& 0-shot         & 14.06\std{0.26}
    & 89.94\std{0.08}  & 54.66\std{0.13}  
    & 88.39\std{0.43}  & 84.29\std{0.47}  & 69.84\std{0.11} \\
& \underline{0-shot + FGC}   & 15.50\std{0.26}  
    & 89.49\std{0.08}  & 53.98\std{0.08}  
    & 89.07\std{0.73}  & 92.75\std{0.29}  & \textbf{71.39}\std{0.17} \\
& 5-shot         & 18.03\std{0.61}  
    & 90.76\std{0.08}  & 56.38\std{0.09}  
    & 81.54\std{1.47}  & 81.96\std{0.37}  & 69.18\std{0.01}  \\
& 5-shot + FGC   & 13.05\std{1.22}  
    & 90.00\std{0.14}  & 55.34\std{0.07}  
    & 80.88\std{1.28}  & 89.58\std{0.14}  & 69.95\std{0.11} \\
\addlinespace[4pt]

\multirow{2}{*}{QLoRA}
& default                       & 28.55\std{0.74}  & 91.72\std{0.15}  & 57.16\std{0.31}  
            & 28.50\std{0.61}  & 77.75\std{0.11}  & 60.85\std{0.33} \\
& \underline{default + FGC}     & \textbf{29.07}\std{0.48}  & \textbf{91.78}\std{0.08}  & \textbf{57.51}\std{0.47}  
            & 28.17\std{2.29}  & 86.48\std{0.13}  & \underline{62.59}\std{0.55} \\

\bottomrule
\end{tabular}
\caption{Detailed results for \texttt{Qwen3.5-9B} on
LAGRANGE$_{\textsc{doc}}$. Values are mean $\pm$ standard deviation
over three runs.}
\label{tab:qwen9b-lagrangedoc}
\end{table*}
\begin{table*}[!htbp]
\centering
\small
\begin{tabular}{@{}llcccccc@{}}
\toprule
\multirow{2}{*}{\bfseries Method} &
\multirow{2}{*}{\bfseries Setting} &
\multicolumn{1}{c}{\bfseries Lexical} &
\multicolumn{2}{c}{\bfseries Semantic Similarity} &
\multicolumn{2}{c}{\bfseries Factual Consistency} &
\multirow{2}{*}{\bfseries Avg} \\
\cmidrule(lr){3-3}\cmidrule(lr){4-5}\cmidrule(lr){6-7}
& & \bfseries BLEU
& \bfseries BERTScore
& \bfseries BLEURT
& \bfseries AlignScore
& \bfseries FactSpotter & \\
\midrule

GAP & BART-base & 15.51\std{0.52}  & 87.84\std{1.35}  & 45.31\std{3.27}  & 25.82\std{7.89}  & 32.45\std{9.08}  & 45.95\std{4.97} \\  \addlinespace[2pt] 

\multirow{2}{*}{FBF}
& \underline{1\textsuperscript{st} stage} & 18.34\std{0.02}  & 86.66\std{0.00}  & 44.41\std{0.06}  & \textbf{59.19}\std{0.07}  & 78.62\std{0.59}  & \underline{61.37}\std{0.12} \\
& 2\textsuperscript{nd} stage & 18.42\std{0.10}  & 86.94\std{0.04}  & 45.05\std{0.18}  & 55.20\std{0.22}  & 79.02\std{0.65}  & 60.89\std{0.12} \\
\addlinespace[4pt]

\multirow{4}{*}{Direct}
& 0-shot         & 16.96\std{0.62}  & 90.18\std{0.08}  & 51.28\std{0.25}  & 33.37\std{0.43}  & 78.34\std{0.16}  & 59.44\std{0.13} \\
& 0-shot + FGC   & 19.40\std{0.06}  & 90.39\std{0.02}  & 51.80\std{0.02}  & 33.95\std{0.26}  & \textbf{85.12}\std{0.08}  & 61.45\std{0.07} \\
& 5-shot         & 19.08\std{0.40}  & 90.59\std{0.05}  & 52.29\std{0.11}  & 34.37\std{0.64}  & 77.43\std{0.33}  & 60.20\std{0.28} \\
& \underline{5-shot + FGC}   & 20.84\std{0.08}  & 90.72\std{0.01}  & 52.72\std{0.00}  & 34.96\std{0.64}  & 84.42\std{0.04}  & \underline{62.06}\std{0.12} \\
\addlinespace[4pt]

\multirow{4}{*}{CoT}
& 0-shot         & 6.96\std{0.46}  & 88.78\std{0.01}  & 48.27\std{0.23}  & 30.50\std{0.33}  & 60.11\std{0.54}  & 52.23\std{0.22} \\
& 0-shot + FGC   & 9.67\std{2.99}  & 89.20\std{0.15}  & 49.35\std{0.47}  & 29.81\std{3.60}  & 70.43\std{3.17}  & 54.94\std{1.88} \\
& 5-shot         & 10.66\std{0.71}  & 89.58\std{0.12}  & 50.28\std{0.30}  & 32.47\std{0.62}  & 67.02\std{0.74}  & 55.50\std{0.42} \\
& \underline{5-shot + FGC}   & 16.50\std{1.53}  & 90.18\std{0.07}  & 51.56\std{0.16}  & 33.78\std{0.61}  & 79.19\std{1.15}  & \underline{59.52}\std{0.62} \\
\addlinespace[4pt]

\multirow{2}{*}{QLoRA}
& default           & 23.97\std{3.22}  & {91.06}\std{0.60}  & {53.94}\std{1.15}  & 35.28\std{1.78}  & 71.38\std{4.55}  & 60.51\std{2.18} \\
& \underline{default + FGC}     &  \textbf{26.29}\std{1.44}  &  \textbf{91.39}\std{0.28}  &  \textbf{54.70}\std{0.52}  & 36.27\std{1.01}  & 81.35\std{2.43}  & \textbf{63.29}\std{1.13}  \\

\bottomrule
\end{tabular}
\caption{Detailed results for \texttt{Qwen3.5-9B} on
\textsc{WikiDocKG}. Values are mean $\pm$ standard deviation over
three runs.}
\label{tab:qwen9b-wikidockg}
\end{table*}

\subsection{Fine-tuning may weaken factual grounding due to noisy data}

QLoRA generally achieves the strongest reference-based performance. On WebNLG, LAGRANGE$_{\text{doc}}$, and \text{WikiDocKG}, it obtains the highest BLEU, BERTScore, and BLEURT scores. On LAGRANGE, QLoRA achieves the highest BLEU, whereas the supervised GAP baseline leads in BERTScore and BLEURT. These results suggest that task-specific adaptation effectively captures the lexical and semantic characteristics of the reference texts.

However, higher reference similarity does not consistently translate into stronger factual consistency. This discrepancy is particularly pronounced on LAGRANGE and LAGRANGE$_{\text{doc}}$. On LAGRANGE$_{\text{doc}}$, for example, AlignScore drops sharply from 85.02 under Direct 0-shot prompting to 28.50 after QLoRA fine-tuning (Table~\ref{tab:qwen9b-lagrangedoc}), even as BLEU increases from 16.54 to 28.55 and the semantic similarity metrics also improve. Unlike the recall-oriented FactSpotter, AlignScore is sensitive to generated information unsupported by the input graph, making this decline particularly informative. The divergence is consistent with residual graph--reference mismatch in LAGRANGE's noisily aligned data, where reference texts frequently contain information absent from or only partially represented in the input graph. Fine-tuning may therefore improve agreement with the reference distribution while encouraging the generation of content not fully supported by the structured input.

On the \text{WikiDocKG} benchmark, no comparable reduction in AlignScore is observed. Unlike the LAGRANGE-derived datasets, \text{WikiDocKG} uses ontology-aware knowledge extraction with substantially broader relation coverage, reducing the extent of graph--reference mismatch despite its automatic construction. Lower AlignScore values may also reflect discourse-level transformations rather than exclusively factual errors. As illustrated in Section~\ref{ssec:illustrations}, aggregation, paraphrasing, and anaphoric reference can make local text--fact correspondences less explicit, even when the underlying information is preserved. This highlights a particular challenge of long-form factuality evaluation: distinguishing unsupported content from valid discourse realizations that depart from direct triple verbalization.

\subsection{Scaling trends across larger models.}
Across model scales, the relative behavior of the method families remains largely stable (Table~\ref{tab:main_results}). Increasing model size yields moderate and non-uniform improvements, while the differences among generation and grounding strategies remain substantial. In particular, larger models do not eliminate the discrepancy between reference similarity and factual consistency. These results indicate that increasing model scale alone does not consistently address the challenges of grounding long-form generation in structured evidence.

\begin{table*}[!htbp]
\centering
\small
\begin{tabular}{llccccc}
\toprule
{\textbf{Dataset}} 
& {\textbf{Method}}
& \textbf{Qwen3.5-9B}
& \textbf{Qwen3.5-27B}
& \textbf{Llama-3.3-70B}
& \textbf{GPT-5.1}
\\
\midrule

\multirow{4}{*}{{WebNLG}}
& FBF    & {78.32}\std{0.09}  & 78.98\std{0.07}   & 77.25\std{0.03}  & 77.04  \\
& Direct & {79.63}\std{0.09}  & 79.87\std{0.14}   & 79.99\std{0.10}  & 78.22  \\
& CoT    & {79.83}\std{0.18}  & 80.02\std{0.13}   & 79.09\std{0.21}  & 79.46  \\
& QLoRA  & {79.87}\std{0.06}  & 80.27\std{0.19}   & 79.97\std{0.16}  & -- \\

\midrule

\multirow{4}{*}{{\scalebox{0.96}{{LAGRANGE}}}}
& FBF    & 72.23\std{0.03}   & 71.82\std{0.03}   & 71.93\std{0.10} & 71.30 \\
& Direct & 74.21\std{0.43}   & 74.70\std{0.07}   & 74.55\std{0.65}  & 73.23 \\
& CoT    & 73.57\std{0.23}   & 73.57\std{0.12}   & 72.32\std{0.11}  & 74.77  \\
& QLoRA  & 66.65\std{1.00}   & 67.48\std{0.17}   & 66.24\std{0.08}  & -- \\

\midrule

\multirow{4}{*}{{\scalebox{0.96}{{LAGRANGE}}\scalebox{1.2}{$_{\textsc{doc}}$}}}
& FBF    & {70.00}\std{0.11}  & 69.14\std{0.14}   & 69.57\std{0.09} & 68.89 \\
& Direct & {71.27}\std{0.04}  & 71.67\std{0.10}   & 72.31\std{0.12} & 71.48 \\
& CoT    & {71.39}\std{0.17}  & 71.58\std{0.09}   & 71.38\std{0.14} &  71.23  \\
& QLoRA  & {62.59}\std{0.55}  & 66.18\std{3.73}   & --  & -- \\

\midrule

\multirow{4}{*}{{WikiDocKG}}
& FBF    & {61.73}\std{0.12}  & 60.36\std{0.20}  & 61.73\std{0.02}  & 58.04 \\
& Direct & {62.06}\std{0.12}  & 62.14\std{0.10}  & 58.46\std{0.58}  & 63.09 \\
& CoT    & {59.52}\std{0.62}  & 56.51\std{0.14}  & 52.74\std{0.32}  & 61.17 \\
& QLoRA  & {63.29}\std{1.13}  & 62.35\std{1.20} & --  & --  \\

\bottomrule

\end{tabular}
\caption{
Performance across model scales. Scores are normalized averages across all evaluation metrics.
}
\label{tab:main_results}
\end{table*}

\subsection{Overall trade-off.}

No single method dominates across all evaluation dimensions. QLoRA generally achieves the strongest lexical and semantic similarity to the references, whereas FBF and FGC more directly preserve or prioritize graph-grounded factual consistency. The differences are especially relevant for document-level generation, where larger graphs and longer outputs introduce additional challenges in content selection, aggregation, and discourse realization. Moreover, the divergence observed on noisily aligned datasets illustrates how reference-based improvements can coincide with the generation of unsupported information. Taken together, these results emphasize the complementary roles of reference similarity, graph-fact coverage, and sensitivity to unsupported content in evaluating KG-to-text generation.

\subsection{Illustrative Analysis of Metric Disagreement in Fact-by-Fact Generation}
\label{ssec:illustrations}

\begin{figure*}[!htbp]
    \centering

    \begin{subfigure}{0.8\textwidth}
        \centering
        \includegraphics[width=0.7\linewidth]{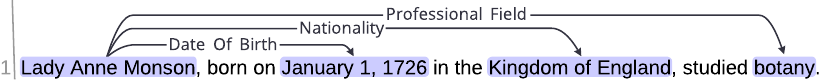}
        \caption{Reference.}
        \label{fig:webnlg_ref}
    \end{subfigure}

    \vspace{1.em}

    \begin{subfigure}{\textwidth}
        \centering
        \includegraphics[width=0.37\linewidth]{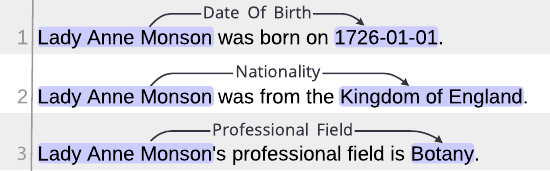}
        \caption{First-stage FBF output. BLEU = 13.2, BERTScore = 92.3,
BLEURT = 69.0, AlignScore = 99.6, FactSpotter = 100.0, Avg = 67.8.}
        \label{fig:webnlg_fbf1}
    \end{subfigure}

    \vspace{1.2em}

    \begin{subfigure}{\textwidth}
        \centering
        \includegraphics[width=\linewidth]{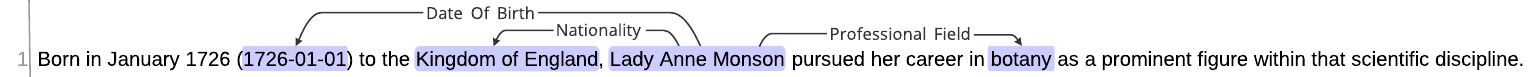}
        \caption{Second-stage FBF output. BLEU = 15.4, BERTScore = 90.9,
BLEURT = 67.8, AlignScore = 5.7, FactSpotter = 66.7, Avg = 41.4.}
        \label{fig:webnlg_fbf2}
    \end{subfigure}

    \vspace{0.6em}

    \caption{Reference annotation and first- and second-stage generations for a WebNLG example.}
    \label{fig:webnlg_fbf_example}
\end{figure*}

To examine the mechanisms behind the aggregate metric differences, we analyze representative first- and second-stage FBF generations produced by \texttt{Qwen3.5-9B} on all four datasets. The examples range from short verbalizations of compact graphs to multi-sentence descriptions of substantially larger inputs. For each example, we compare the reference, independent triple realizations, and discourse-naturalized output alongside their evaluation scores. The cases illustrate how graph--reference mismatch, added or reinterpreted content, and discourse restructuring can affect reference-based and graph-grounded metrics differently, particularly in long-form generation.

Fig.~\ref{fig:webnlg_fbf_example} presents a WebNLG instance with three input triples:
{(Lady Anne Monson, dateOfBirth, 1726-01-01)},
{(Lady Anne Monson, nationality, Kingdom of England)}, and
{(Lady Anne Monson, professionalField, Botany)}.
The first-stage FBF output realizes these facts directly, achieving an AlignScore of 99.6 and a FactSpotter score of 100.0 despite repetitive phrasing. The second-stage rewrite is more natural and increases BLEU from 13.2 to 15.4, while BERTScore and BLEURT change only modestly. However, AlignScore falls to 5.7 and FactSpotter to 66.7. The rewrite retains the central biographical information but adds the graph-unsupported description of Lady Anne Monson as a ``prominent figure'' and expresses the \textit{professional field} relation less explicitly. Even in this short example, a modest change in reference similarity accompanies a much larger change in measured factual alignment.

\begin{figure*}[!t]
    \centering

    \begin{subfigure}{\textwidth}
        \centering
        \includegraphics[width=0.69\linewidth]{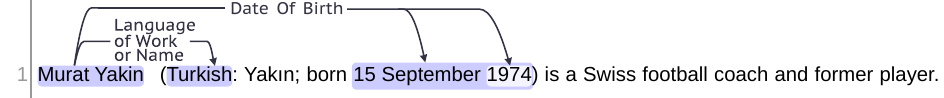}
        \caption{Reference.}
        \label{fig:lagrange_ref}
    \end{subfigure}

    \vspace{1.6em}

    \begin{subfigure}{\textwidth}
        \centering
        \includegraphics[width=0.3\linewidth]{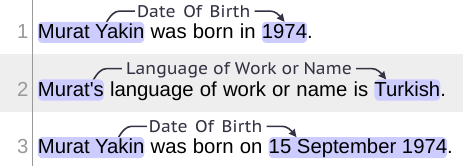}
        \caption{First-stage FBF output.
    BLEU = 8.2, BERTScore = 86.1,
    BLEURT = 50.6, AlignScore = 99.7,
    FactSpotter = 100, Avg = 57.9.}
        \label{fig:lagrange_fbf1}
    \end{subfigure}

    \vspace{1.6em}

    \begin{subfigure}{\textwidth}
        \centering
        \includegraphics[width=0.7\linewidth]{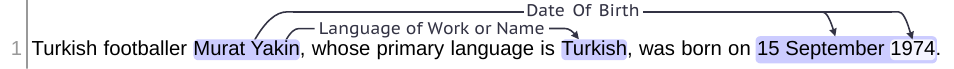}
        \caption{Second-stage FBF output.
    BLEU = 9.9, BERTScore = 88.5,
    BLEURT = 63.6, AlignScore = 55.3,
    FactSpotter = 66.7, Avg = 47.4.}
        \label{fig:lagrange_fbf2}
    \end{subfigure}

    \vspace{0.6em}

    \caption{Reference annotation and first- and second-stage generations for a LAGRANGE example.}
    \label{fig:lagrange_fbf_example}
\end{figure*}

Fig.~\ref{fig:lagrange_fbf_example} shows a LAGRANGE instance with three input triples:
{(Murat Yakin, date of birth, 1974)},
{(Murat, language of work or name, Turkish)}, and
{(Murat Yakin, date of birth, 15 September 1974)}.
The first-stage output follows the graph closely, achieving an AlignScore of 99.7 and a FactSpotter of 100.0, but renders the predicate \textit{language of work or name} almost literally, resulting in repetitive and unnatural phrasing.

The reference describes Murat Yakin as a Swiss football coach and former player, although these details are not represented in the input triples. The second-stage rewrite introduces similar background information by describing him as a footballer and also over-interprets the \textit{language of work or name} relation. BLEU and BERTScore increase from 8.2 to 9.9 and from 86.1 to 88.5, respectively, whereas AlignScore decreases from 99.7 to 55.3 and FactSpotter from 100.0 to 66.7. This case illustrates how graph--reference mismatch can reward generated background information that is plausible in the reference but not supported by the structured input.

\begin{figure*}[!t]
    \centering

    \begin{subfigure}{\textwidth}
        \centering
        \includegraphics[width=\linewidth]{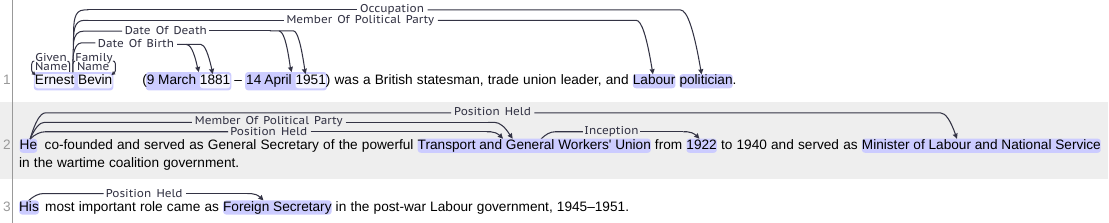}
        \caption{Reference.}
        \label{fig:lagrange_doc_ref}
    \end{subfigure}

    \vspace{1.6em}

    \begin{subfigure}{\textwidth}
        \centering
        \includegraphics[width=\linewidth]{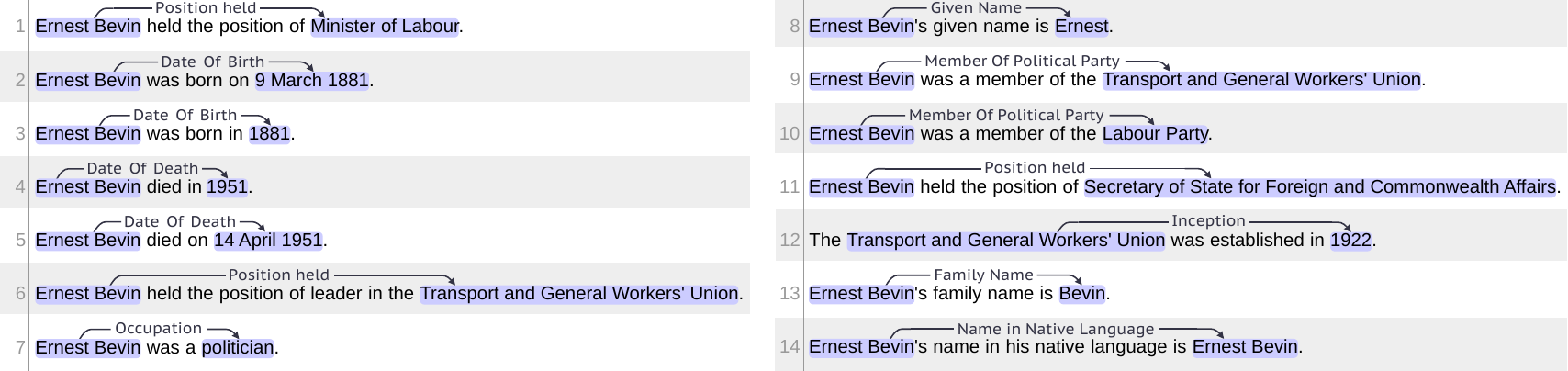}
        \caption{First-stage FBF output. BLEU=6.9, BERTScore=84.9, BLEURT=51.4, AlignScore=90.3, FactSpotter=92.9, Avg=53.6.}
        \label{fig:lagrange_doc_fbf1}
    \end{subfigure}

    \vspace{1.6em}

    \begin{subfigure}{\textwidth}
        \centering
        \includegraphics[width=\linewidth]{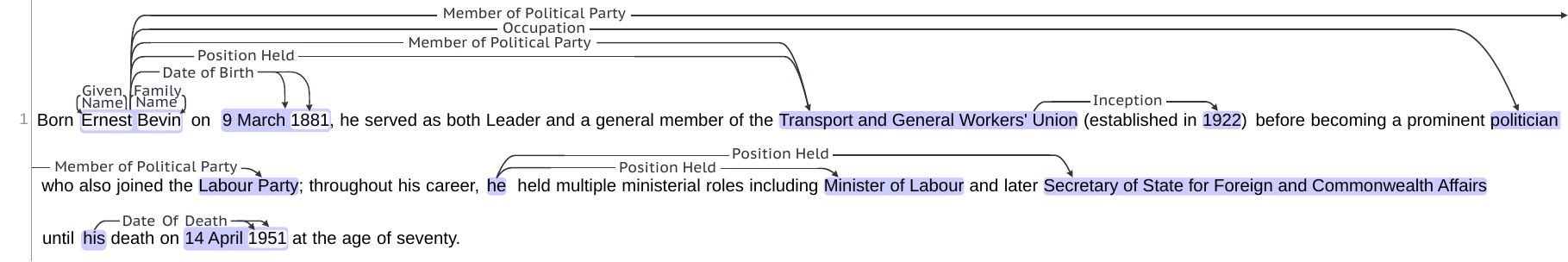}
        \caption{Second-stage FBF output. BLEU=13.8, BERTScore=88.9, BLEURT=51.8, AlignScore=9.2, FactSpotter=71.4, Avg=37.7.}
        \label{fig:lagrange_doc_fbf2}
    \end{subfigure}

    \vspace{0.6em}

    \caption{Reference annotation and first- and second-stage generations for a LAGRANGE$_{\textsc{doc}}$ example.}
    \label{fig:lagrange_doc_fbf_example}
\end{figure*}

Fig.~\ref{fig:lagrange_doc_fbf_example} shows a
LAGRANGE$_{\textsc{doc}}$ example with 14 input triples:

\begin{enumerate}
    \item ({Ernest Bevin}, {member of political party}, {Labour Party})
    \item ({Ernest Bevin}, {member of political party}, {Transport and General Workers' Union})
    \item ({Ernest Bevin}, {date of death}, {1951})
    \item ({Ernest Bevin}, {position held}, {Secretary of State for Foreign and Commonwealth Affairs})
    \item ({Ernest Bevin}, {position held}, {Minister of Labour})
    \item ({Ernest Bevin}, {given name}, {Ernest})
    \item ({Transport and General Workers' Union}, {inception}, {1922})
    \item ({Ernest Bevin}, {date of birth}, {9 March 1881})
    \item ({Ernest Bevin}, {family name}, {Bevin})
    \item ({Ernest Bevin}, {occupation}, {politician})
    \item ({Ernest Bevin}, {date of death}, {14 April 1951})
    \item ({Ernest Bevin}, {name in native language}, {Ernest Bevin})
    \item ({Ernest Bevin}, {date of birth}, {1881})
    \item ({Ernest Bevin}, {position held}, {Transport and General Workers' Union})
\end{enumerate}

The LAGRANGE$_{\textsc{doc}}$ graph contains repeated and partially overlapping facts, including dates represented at different levels of specificity. Its first-stage realization retains most graph facts (AlignScore 90.3; FactSpotter 92.9), although it already introduces relation-level drift by interpreting the \textit{position held} relation involving the Transport and General Workers' Union as the position of ``leader.''

The second-stage output (Fig.~\ref{fig:lagrange_doc_fbf_example}(c)) is more compact and raises BLEU from 6.9 to 13.8 and BERTScore from 84.9 to 88.9, while BLEURT remains nearly unchanged (51.4 to 51.8). At the same time, AlignScore drops from 90.3 to 9.2 and FactSpotter from 92.9 to 71.4. The rewrite retains the unsupported ``leader'' interpretation and introduces Bevin's age at death, which can be inferred from the supplied dates but is not explicitly encoded as a graph fact. It also combines multiple triple realizations and replaces repeated names with anaphoric expressions. The larger decrease in AlignScore than in FactSpotter illustrates how document-level rewriting can affect measured alignment through both content-level changes and less explicit local fact--text correspondences.

\begin{figure*}[!t]
    \centering
        \centering
        \includegraphics[width=\linewidth]{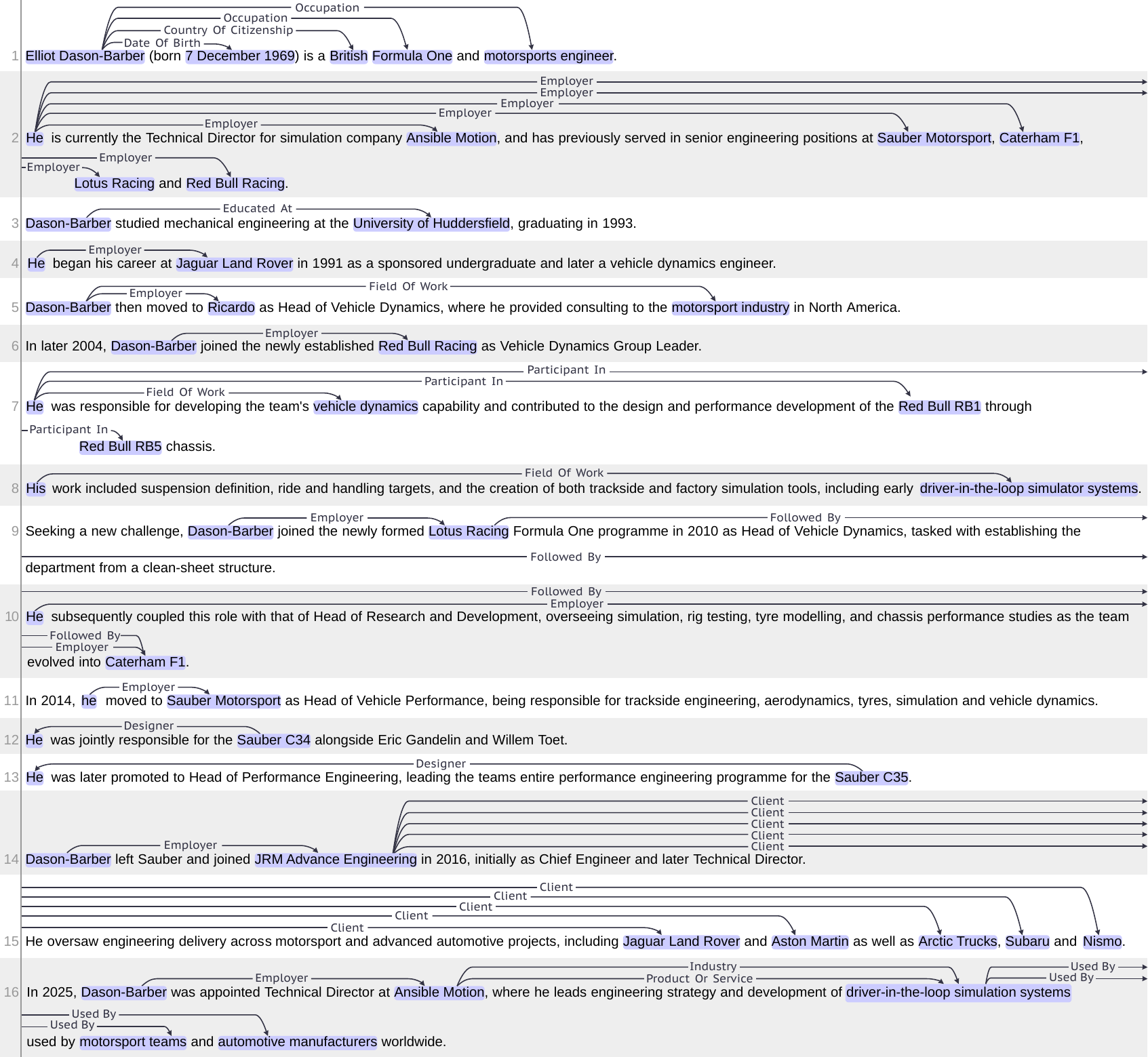}
    \caption{Reference annotation for a WikiDocKG example.}
    \label{fig:wikidockg_ref}
\end{figure*}

\begin{figure*}[!t]
    \centering

        \includegraphics[width=\linewidth]{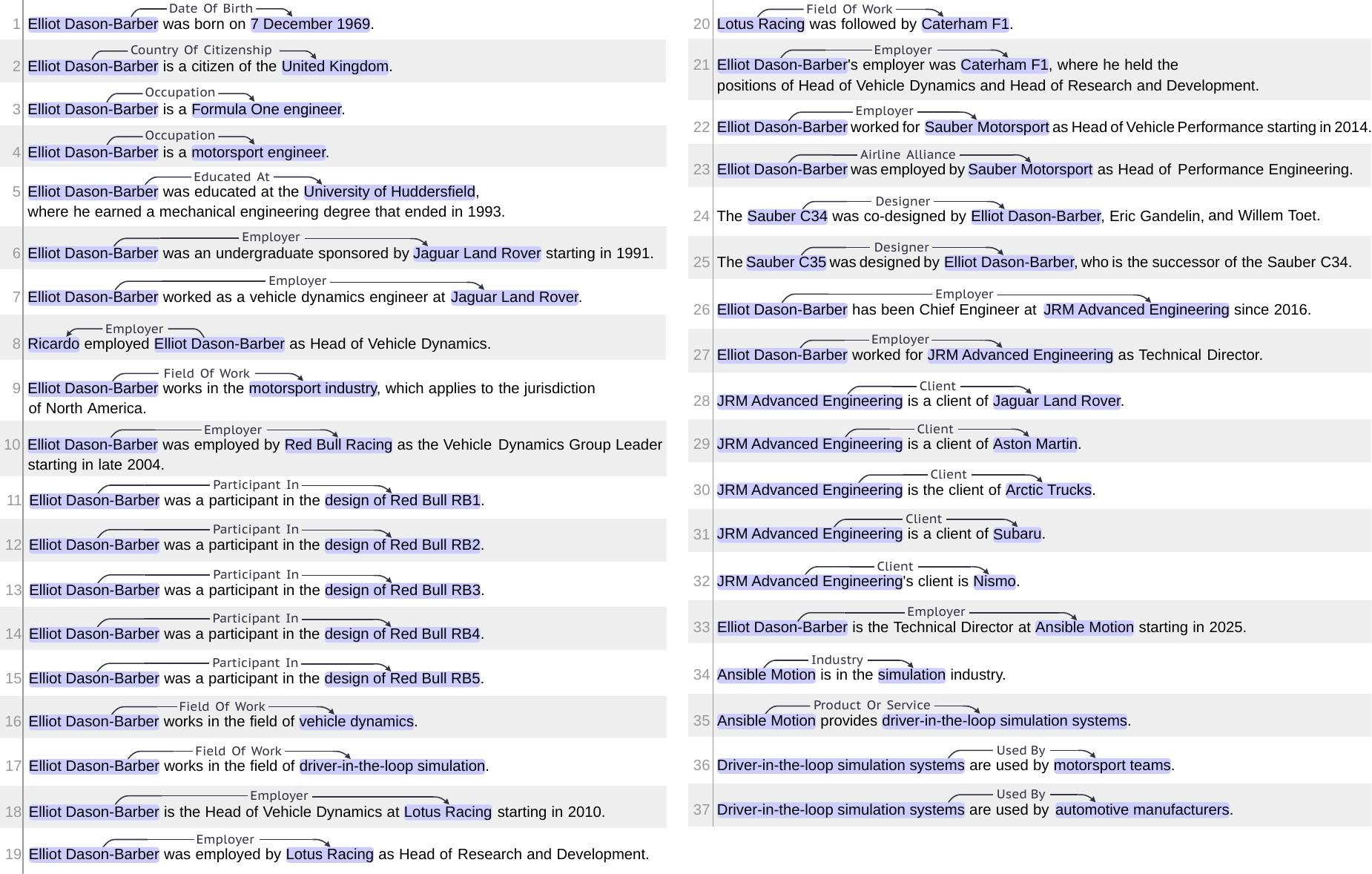}
        \label{fig:wikidockg_fbf2a}
    \caption{First-stage FBF output for the WikiDocKG example, split across two panels for readability. BLEU = 15.8, BERTScore = 87.4, BLEURT = 45.3, AlignScore = 43.5, FactSpotter = 100.0, Avg = 48.2.}
    \label{fig:wikidockg_fbf-I_example}
\end{figure*}

\begin{figure*}[!t]
    \centering
        \centering
        \includegraphics[width=\linewidth]{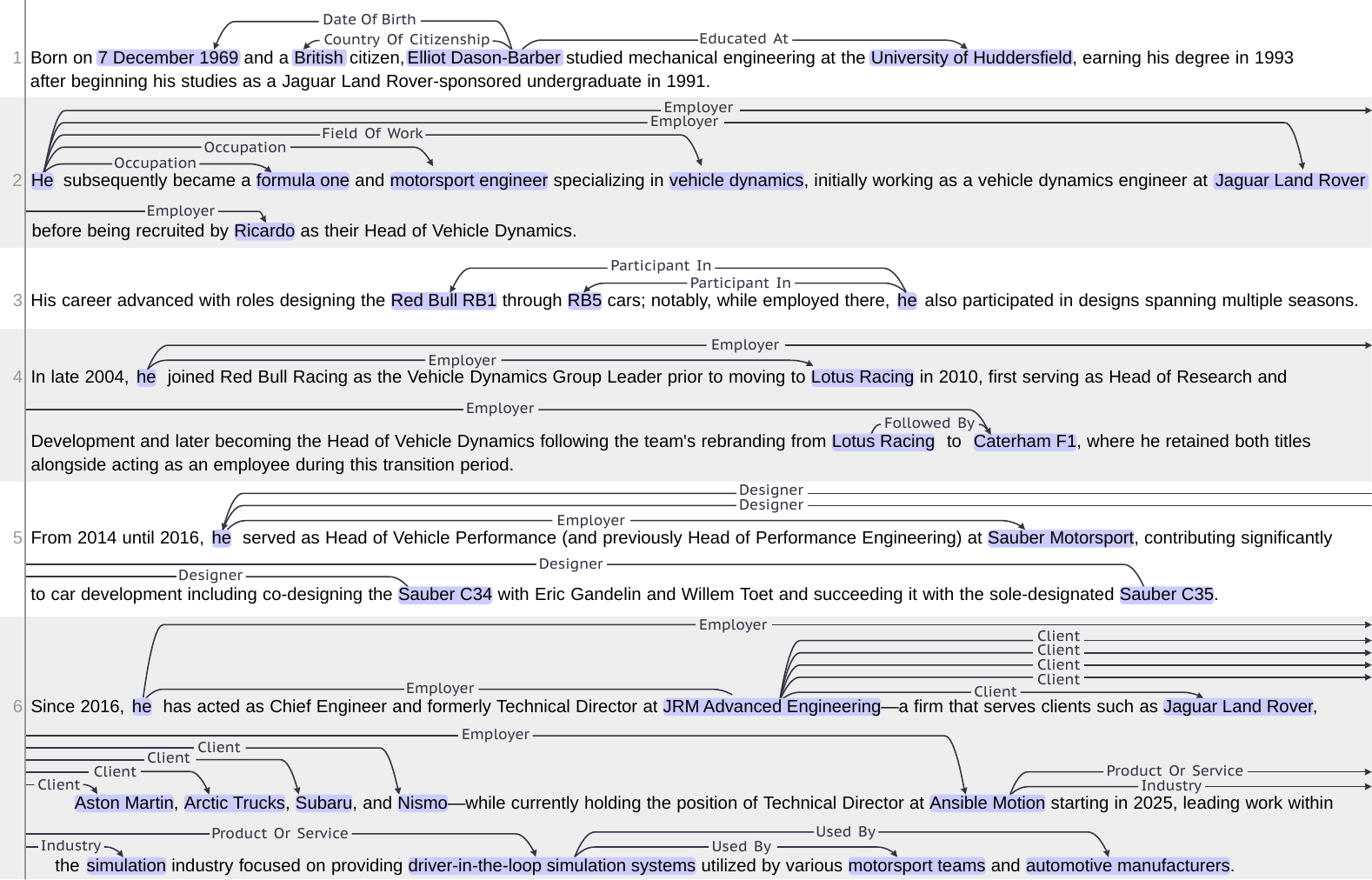}

    \caption{Second-stage FBF output for the WikiDocKG example. BLEU = 18.4, BERTScore = 89.6, BLEURT = 40.7, AlignScore = 23.6, FactSpotter = 86.5, Avg = 42.8.}
    \label{fig:wikidockg_fbf-II_example}
\end{figure*}

The WikiDocKG triples for the example shown in
Figs.~\ref{fig:wikidockg_ref}--\ref{fig:wikidockg_fbf-II_example} are:

\begin{enumerate}
    \item ({Elliot Dason-Barber}, {date of birth}, {7 December 1969})

    \item ({Elliot Dason-Barber}, {country of citizenship}, {United Kingdom})

    \item ({Elliot Dason-Barber}, {occupation}, {Formula One engineer})

    \item ({Elliot Dason-Barber}, {occupation}, {motorsport engineer})

    \item ({Elliot Dason-Barber}, {educated at}, {University of Huddersfield})
    \textlangle {academic degree}: {mechanical engineering}; {end time}: {1993} \textrangle

    \item ({Elliot Dason-Barber}, {employer}, {Jaguar Land Rover})
    \textlangle {start time}: {1991}; {position held}: {sponsored undergraduate} \textrangle

    \item ({Elliot Dason-Barber}, {employer}, {Jaguar Land Rover})
    \textlangle {position held}: {vehicle dynamics engineer} \textrangle

    \item ({Elliot Dason-Barber}, {employer}, {Ricardo})
    \textlangle {position held}: {Head of Vehicle Dynamics} \textrangle

    \item ({Elliot Dason-Barber}, {field of work}, {motorsport industry})
    \textlangle {applies to jurisdiction}: {North America} \textrangle

    \item ({Elliot Dason-Barber}, {employer}, {Red Bull Racing})
    \textlangle {start time}: {late 2004}; {position held}: {Vehicle Dynamics Group Leader} \textrangle

    \item ({Elliot Dason-Barber}, {participant in}, {design of Red Bull RB1})

    \item ({Elliot Dason-Barber}, {participant in}, {design of Red Bull RB2})

    \item ({Elliot Dason-Barber}, {participant in}, {design of Red Bull RB3})

    \item ({Elliot Dason-Barber}, {participant in}, {design of Red Bull RB4})

    \item ({Elliot Dason-Barber}, {participant in}, {design of Red Bull RB5})

    \item ({Elliot Dason-Barber}, {field of work}, {vehicle dynamics})

    \item ({Elliot Dason-Barber}, {field of work}, {driver-in-the-loop simulation})

    \item ({Elliot Dason-Barber}, {employer}, {Lotus Racing})
    \textlangle {start time}: {2010}; {position held}: {Head of Vehicle Dynamics} \textrangle

    \item ({Elliot Dason-Barber}, {employer}, {Lotus Racing})
    \textlangle {position held}: {Head of Research and Development} \textrangle

    \item ({Lotus Racing}, {followed by}, {Caterham F1})

    \item ({Elliot Dason-Barber}, {employer}, {Caterham F1})
    \textlangle {position held}: {Head of Vehicle Dynamics}; {position held}: {Head of Research and Development} \textrangle

    \item ({Elliot Dason-Barber}, {employer}, {Sauber Motorsport})
    \textlangle {start time}: {2014}; {position held}: {Head of Vehicle Performance} \textrangle

    \item ({Elliot Dason-Barber}, {employer}, {Sauber Motorsport})
    \textlangle {position held}: {Head of Performance Engineering} \textrangle

    \item ({Sauber C34}, {designer}, {Elliot Dason-Barber})
    \textlangle {co-designer}: {Eric Gandelin}; {co-designer}: {Willem Toet} \textrangle

    \item ({Sauber C35}, {designer}, {Elliot Dason-Barber})
    \textlangle {series ordinal}: {successor of Sauber C34} \textrangle

    \item ({Elliot Dason-Barber}, {employer}, {JRM Advanced Engineering})
    \textlangle {start time}: {2016}; {position held}: {Chief Engineer} \textrangle

    \item ({Elliot Dason-Barber}, {employer}, {JRM Advanced Engineering})
    \textlangle {position held}: {Technical Director} \textrangle

    \item ({JRM Advanced Engineering}, {client}, {Jaguar Land Rover})

    \item ({JRM Advanced Engineering}, {client}, {Aston Martin})

    \item ({JRM Advanced Engineering}, {client}, {Arctic Trucks})

    \item ({JRM Advanced Engineering}, {client}, {Subaru})

    \item ({JRM Advanced Engineering}, {client}, {Nismo})

    \item ({Elliot Dason-Barber}, {employer}, {Ansible Motion})
    \textlangle {position held}: {Technical Director}; {start time}: {2025} \textrangle

    \item ({Ansible Motion}, {industry}, {simulation})

    \item ({Ansible Motion}, {product or service}, {driver-in-the-loop simulation systems})

    \item ({driver-in-the-loop simulation systems}, {used by}, {motorsport teams})

    \item ({driver-in-the-loop simulation systems}, {used by}, {automotive manufacturers})
\end{enumerate}

In the \textsc{WikiDocKG} example (Figs.~\ref{fig:wikidockg_ref}--\ref{fig:wikidockg_fbf-II_example}), the graph contains richer temporal and role qualifiers than the LAGRANGE$_{\textsc{doc}}$ example, providing more explicit information for constructing a longer narrative. The first-stage output achieves a FactSpotter score of 100.0 but an AlignScore of 43.5, already illustrating a difference between graph-fact coverage and estimated textual alignment. The second-stage rewrite increases BLEU from 15.8 to 18.4 and BERTScore from 87.4 to 89.6, whereas BLEURT decreases from 45.3 to 40.7. AlignScore also decreases to 23.6, and FactSpotter to 86.5.

This example illustrates how the second-stage rewrite compresses the input triples into a more coherent narrative while introducing several temporal and relational inferences. It describes Dason-Barber's employment at Sauber as lasting ``from 2014 until 2016,'' although the graph provides only the 2014 start date; the end date appears in the reference but not in the input. It also imposes an ordering on his Sauber roles that the graph does not specify, and misinterprets the \textit{successor of} qualifier linking Sauber C35 to Sauber C34 as a claim about Dason-Barber's design succession. The rewrite additionally relies on anaphora and temporal transitions such as ``subsequently,'' ``prior to,'' and ``following,'' which improve narrative continuity but can carry implications beyond the explicit triples. At the same time, it corrects the direction of the \textit{client} relation, which the first-stage output incorrectly expresses as ``JRM Advanced Engineering is a client of [multiple clients]'' (Fig.~\ref{fig:wikidockg_fbf-I_example}). The second stage thus both repairs a local realization error and introduces new temporal and relational interpretations.

Overall, these examples demonstrate that reference similarity and graph-grounded factual consistency assess different properties of KG-to-text outputs. When reference texts contain information absent from the graph, greater reference similarity can coincide with additional graph-unsupported content. Conversely, literal verbalization can achieve strong graph-fact coverage without producing natural or cohesive prose.
The contrast between the two FBF stages also highlights a specific challenge of long-form generation: aggregation, coreference, and temporal framing improve discourse organization but may introduce unsupported implications or make fact--text correspondences harder for automatic metrics to recognize. FactSpotter's recall-oriented coverage and AlignScore's alignment estimates therefore provide complementary, rather than interchangeable, evidence. Although the examples concern FBF, these metric sensitivities also inform the interpretation of non-uniform AlignScore changes under other approaches.

\subsection{Error Analysis}
\label{ssec:error_analysis}

We further analyze errors made by the two strongest FGC-guided configurations, \texttt{Qwen3.5-9B} and \texttt{Qwen3.5-27B} with QLoRA fine-tuning, to identify remaining challenges in long-form KG-to-text generation. We manually inspect 50 examples from the \text{WikiDocKG} test split and compare the generated outputs against their corresponding input graphs. The analysis was conducted by a single annotator; inter-annotator agreement was therefore not assessed.

The unit of analysis is an individual semantic fact corresponding to a subject--predicate--object assertion. We assess graph--text correspondence bidirectionally, examining whether each input graph fact is expressed in the generated text and whether each generated factual assertion is supported by the input graph. We distinguish four categories:

\begin{itemize}
    \item {Correctly grounded facts:} facts represented in the input graph whose semantic content is accurately expressed in the generated text.

    \item {Omitted graph facts:} facts represented in the input graph whose semantic content is absent from the generated text.

    \item {Unsupported facts:} factual assertions introduced during generation that are not supported by the input graph.

    \item {Misinterpreted facts:} incorrect realizations of input graph facts in which the original semantic content is altered, for example through relation reversal, entity     substitution, incorrect attribution, or unsupported temporal or relational specification.
\end{itemize}

The assessment is based on semantic correspondence and accommodates valid paraphrasing, aggregation, coreference, and cross-sentence realization of graph facts. Representative examples of these correspondences and factual deviations are provided in Section~\ref{ssec:illustrations} (Fig.~3--8). The reported proportions are calculated over the total number of assessed factual units, comprising input graph facts and additional unsupported assertions introduced during generation. Each factual unit is assigned to a single category to avoid double counting.

Overall, 90\% of the assessed factual units are correctly grounded, while the remaining 10\% correspond to factual omissions or relational deviations. Thus, even the strongest evaluated configurations occasionally introduce factual deviations despite fine-tuning and factuality-guided candidate selection. The remaining errors are not limited to arbitrary hallucinations but frequently arise from transformations of explicit graph relations during document generation.

Manual inspection identifies two recurring error categories. Incomplete realization (3\%) occurs when a relation, qualifier, or secondary entity is omitted from the generated text. Relation-level reinterpretation (7\%) occurs when the relevant entities are mentioned but their relationship is altered, reversed, or made more specific than the graph supports. These patterns are consistent with the illustrative examples in Section~\ref{ssec:illustrations}, where discourse naturalization can both resolve local realization issues and introduce unsupported temporal or relational inferences.

The automatic metrics further illustrate the challenges of long-form KG-to-text generation assessment. Factually grounded and graph-deviating outputs can receive overlapping scores, while different factuality metrics may respond differently to the same discourse transformations. Aggregation, paraphrasing, and anaphoric reference can reduce the explicitness of local text--fact correspondences without necessarily removing the underlying information. Conversely, outputs that closely resemble the reference may still introduce facts unsupported by the input graph. These observations reinforce the importance of evaluating graph-fact coverage and unsupported content alongside reference similarity when assessing long-form KG-to-text generation.

\section{Conclusion}
\label{sec:conclusion}

This work investigates long-form KG-to-text generation from substantially larger and more complex knowledge graphs than those typically considered in sentence-level benchmarks. We introduced LAGRANGE$_{\text{doc}}$ and \text{WikiDocKG}, two benchmarks designed to evaluate document-level generation from larger graphs with diverse relational structures. Across four datasets and multiple model scales, we compared direct and chain-of-thought prompting, fact-by-fact generation, factuality-guided candidate selection, supervised graph-aware generation, and QLoRA fine-tuning.

The results reveal a persistent discrepancy between reference similarity and source-graph faithfulness. QLoRA generally achieves the strongest lexical and semantic similarity to reference texts, but these gains can coincide with weaker factual alignment, particularly on the noisily aligned LAGRANGE-derived datasets. In contrast, fact-by-fact generation preserves strong local fact--text correspondence, while \text{FGC} consistently improves graph-fact coverage through inference-time candidate selection. Our illustrative analysis further demonstrates that discourse operations, including aggregation, coreference, and temporal inference, can improve text organization while introducing unsupported implications or altering explicit fact--text correspondences. These transformations also affect factual-consistency metrics differently, highlighting the challenges of evaluating long-form generation. Increasing model scale alone does not eliminate these grounding challenges.

Overall, our findings establish that reference similarity, source-graph faithfulness, and discourse quality are complementary rather than interchangeable dimensions of long-form KG-to-text evaluation. To support reproducible research, we release LAGRANGE$_{\text{doc}}$, \text{WikiDocKG}, their construction pipelines, and the evaluation tools used in this study. The \text{WikiDocKG} pipeline also supports benchmark regeneration from newer Wikipedia dumps, enabling continued evaluation as language models and their potential training corpora evolve.

Future work will investigate discourse planning and realization in KG-to-text generation from large knowledge graphs, including the influence of input fact ordering on discourse organization. In collaboration with discourse linguistics specialists, we aim to examine thematic progression, rhetorical structure, referential coherence, and the cognitive accessibility of generated documents alongside factual faithfulness.

\section*{Limitations}

This study focuses on English, general-domain KG-to-text generation using Wikipedia-derived or Wikidata-aligned resources. The findings may therefore not generalize directly to specialized domains, such as biomedical, legal, or enterprise applications, where graph schemas, relation semantics, and discourse conventions differ. Multilingual and cross-lingual generation also remain outside the scope of our experiments.

FactSpotter serves both as the selection criterion for \text{FGC} and as a reported factuality metric, so improvements in its score alone do not constitute independent evidence of better grounding. We address this through complementary metrics, particularly AlignScore, but automatic evaluation remains sensitive to the linguistic realization of graph facts. Our manual analysis of 50 \text{WikiDocKG} examples provides additional diagnostic evidence but does not constitute a comprehensive human evaluation across all datasets and model configurations. Computational constraints also limit repeated evaluations of proprietary models and fine-tuning at the largest model scale.

\section*{Data and software availability}
The data and code for this study are publicly available \\at \url{https://github.com/tchewik/long-kg-to-text}.

\appendices

\section{WikiDocKG Construction Details}
\label{app:wikidockg}

\subsection{Test Split Diagnostics}
\label{app:test_split_diagnostics}

\begin{figure*}[hbtp]
    \centering
    \begin{subfigure}[t]{0.4\textwidth}
        \centering
        \includegraphics[width=\linewidth]{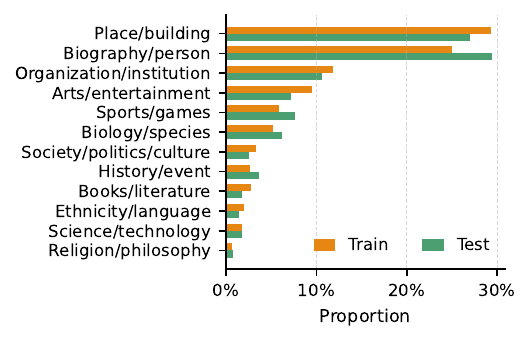}
        \caption{Topic distribution}
    \end{subfigure}
    \hfill
    \begin{subfigure}[t]{0.285\textwidth}
        \centering
        \includegraphics[width=\linewidth]{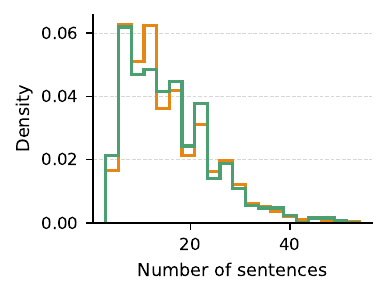}
        \caption{Document length}
    \end{subfigure}
    \hfill
    \begin{subfigure}[t]{0.29\textwidth}
        \centering
        \includegraphics[width=\linewidth]{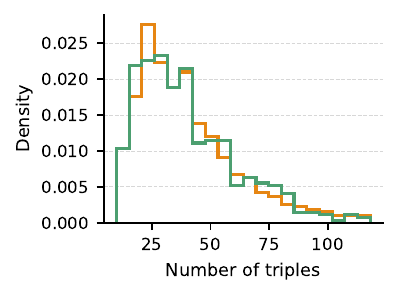}
        \caption{Graph size}
    \end{subfigure}

    \caption{Train/test distributions of WikiDocKG topics, document lengths,
    and graph sizes.}
    \label{fig:wikidockg_distributions}
\end{figure*}

We further verify the comparability of the train and test partitions with respect to topic, document length, and graph size. Document length is measured by the number of sentences and graph size by the number of extracted triples.

For topical analysis, we assign each document a coarse-grained topic label using the same pretrained multilingual NLI model described in Section~\ref{sec:data}. We evaluate a fixed set of candidate topic labels using the hypothesis template ``This Wikipedia article is about ...'' and assign the label with the highest entailment probability. For efficiency, classification is performed on a truncated prefix of each document. These labels are used only for comparing topic distributions and do not form part of WikiDocKG itself.

Fig.~\ref{fig:wikidockg_distributions} shows the resulting distributions. We observe no substantial differences between the train and test partitions in topic composition, document length, or graph size.

\subsection{Data and Ethical Considerations}

All datasets used in this work are derived from publicly available Wikipedia text and/or Wikidata triples. They are not constructed from private user data. Because these resources describe real-world entities, they may nevertheless contain publicly available information about individuals, including public figures. Our construction procedure does not introduce additional personal identifiers or infer private attributes. The Wikipedia-derived textual content is subject to the applicable Creative Commons Attribution-ShareAlike 4.0 (CC BY-SA 4.0) licensing and attribution requirements.

\section{Normalization Bounds for the Aggregate Score}
\label{app:metrics_normalization}

Table~\ref{tab:avg_metric_stats} reports the metric-specific normalization bounds selected based on the observed score ranges. Each metric is normalized separately for each sample, using the same metric-specific bounds across all configurations to ensure comparability of the aggregate scores. BLEU is computed at the instance level for this purpose. The upper normalization bound of 1.10 for BLEURT accounts for the fact that its scores are not theoretically restricted to the interval $[0,1]$.

\begin{table}[!hbtp]
\small
\centering
\caption{Normalization bounds used for the aggregate Avg score.}
\label{tab:avg_metric_stats}
\begin{tabular}{lcc}
\toprule
Metric & Lower bound & Upper bound \\
\midrule
BLEU         & 0.00 & 1.00 \\
BERTScore    & 0.75 & 1.00 \\
BLEURT       & 0.15 & 1.10 \\
AlignScore   & 0.00 & 1.00 \\
FactSpotter  & 0.00 & 1.00 \\
\bottomrule
\end{tabular}
\end{table}

\section{Hyperparameters}
\label{appendix:hyperparameters}

Table~\ref{tab:decoding-hparams} reports the decoding hyperparameters used for prompting-based methods. Values reported in the form $a / b / c / d$ correspond to WebNLG, LAGRANGE, LAGRANGE$_{\text{doc}}$, and \text{WikiDocKG}, respectively. Generation limits are determined empirically for each dataset, accounting for the more compact realization of graph information compared with the original reference texts. Such compression is illustrated by the \text{WikiDocKG} example in Section~\ref{ssec:illustrations}, where 16 reference sentences are condensed into six generated sentences during FBF discourse naturalization. The reported temperature applies to open-weight models; GPT-5.1 uses the decoding settings described in Section~\ref{sec:experimental_setup}.

\begin{table}[!hbtp]
\centering
\footnotesize
\caption{Decoding hyperparameters.}
\label{tab:decoding-hparams}
\begin{tabular}{lc}
\toprule
\textbf{Hyperparameter} & \textbf{Value} \\
\midrule
Maximum new tokens & 128 / 128 / 256 / 512 \\
Temperature & 0.7 \\
Top-$p$ & 0.9 \\
Repetition penalty & 1.0–1.4 \\
\bottomrule
\end{tabular}
\end{table}

The maximum training sequence lengths are constrained by the available GPU memory and reflect a practical trade-off between computational feasibility and the amount of supervised information retained during task-specific adaptation. Table~\ref{tab:qlora-hparams} reports the hyperparameters used for QLoRA fine-tuning. For longer training instances, these constraints may result in partial truncation of target sequences, reducing the amount of effective supervision available during fine-tuning. The maximum source length may result in truncation of the graph representation for larger WikiDocKG instances.

\begin{table}[!hbtp]
\centering
\footnotesize
\caption{QLoRA fine-tuning hyperparameters.}
\label{tab:qlora-hparams}
\begin{tabular}{lc}
\toprule
\textbf{Hyperparameter} & \textbf{Value} \\
\midrule
Epochs & 1 \\
Learning rate & $2\times10^{-4}$ \\
Learning-rate scheduler & Constant with warmup \\
Warmup ratio & 0.03 \\
Batch size & 1 \\
Gradient accumulation steps & 4 / 4 / 2 / 1 \\
Maximum sequence length & 256 / 256 / 512 / 1024 \\
Maximum gradient norm & 0.3 \\
LoRA rank ($r$) & 16 \\
LoRA scaling factor ($\alpha$) & 32 \\
LoRA dropout & 0.05 \\
Quantization & 4-bit \\
Generation temperature & 0.7 \\
Generation top-$p$ & 0.9 \\
\bottomrule
\end{tabular}
\end{table}

Table~\ref{tab:gap-hparams} reports the hyperparameters used for the GAP baseline. 

\begin{table}[!hbtp]
\centering
\footnotesize
\caption{GAP fine-tuning hyperparameters.}
\label{tab:gap-hparams}
\begin{tabular}{lc}
\toprule
\textbf{Hyperparameter} & \textbf{Value} \\
\midrule
Backbone model & BART-base \\
Epochs & 40 / 20 / 20 / 20 \\
Early stopping patience & 3 \\
Checkpoint selection & Best validation BLEU \\
Learning rate & $2\times10^{-5}$ \\
Learning-rate scheduler & Linear with warmup \\
Warmup ratio & 0.03 \\
Batch size & 16 / 8 / 8 / 2 \\
Gradient accumulation steps & 1 / 2 / 2 / 8 \\
Effective batch size & 16 \\
Maximum source length & 256 / 512 / 512 / 512 \\
Maximum new tokens & 128 / 128 / 256 / 512 \\
Maximum graph nodes & 50 / 64 / 64 / 512 \\
Relation nodes & Enabled \\
Type encoding & Enabled \\
Graph dropout & 0.1 \\
Beam size & 5 / 5 / 5 / 3 \\
Length penalty & 1.0 / 1.0 / 2.0 / 2.0 \\
\bottomrule
\end{tabular}
\end{table}

\bibliographystyle{IEEEtran}
\bibliography{custom}

@string{jan = "January"}

@string{mar = "March"}

@string{apr = "April"}

@string{may = "May"}

@string{jun = "June"}

@string{jul = "July"}

@string{aug = "August"}

@string{sep = "September"}

@string{oct = "October"}

@string{nov = "November"}

@string{dec = "December"}

@inproceedings{bert-score,
  title={{BERTS}core: Evaluating Text Generation with {BERT}},
  author={Tianyi Zhang and Varsha Kishore and Felix Wu and Kilian Q. Weinberger and Yoav Artzi},
  booktitle={International Conference on Learning Representations},
  year={2020},
  url={https://openreview.net/forum?id=SkeHuCVFDr}
}

@misc{hu2021loralowrankadaptationlarge,
  title={{L}o{RA}: Low-Rank Adaptation of Large Language Models}, 
  author={Edward J. Hu and Yelong Shen and Phillip Wallis and Zeyuan Allen-Zhu and Yuanzhi Li and Shean Wang and Lu Wang and Weizhu Chen},
  year={2021},
  eprint={2106.09685},
  archivePrefix={arXiv},
  primaryClass={cs.CL},
  url={https://arxiv.org/abs/2106.09685}, 
}

@inproceedings{cot,
 author = {Wei, Jason and Wang, Xuezhi and Schuurmans, Dale and Bosma, Maarten and ichter, brian and Xia, Fei and Chi, Ed and Le, Quoc V and Zhou, Denny},
 booktitle = {Advances in Neural Information Processing Systems},
 editor = {S. Koyejo and S. Mohamed and A. Agarwal and D. Belgrave and K. Cho and A. Oh},
 pages = {24824--24837},
 publisher = {Curran Associates, Inc.},
 title = {Chain-of-Thought Prompting Elicits Reasoning in Large Language Models},
 volume = {35},
 year = {2022}
}

@inproceedings{wang2026EssenceBench,
  title={Rethinking {LLM} Evaluation: {C}an We Evaluate {LLM}s with 200× Less Data?}, 
  author={Shaobo Wang and Cong Wang and Wenjie Fu and Yue Min and Mingquan Feng and Isabel Guan and Xuming Hu and Conghui He and Cunxiang Wang and Kexin Yang and Xingzhang Ren and Fei Huang and Dayiheng Liu and Linfeng Zhang},
  booktitle={International Conference on Learning Representations (ICLR)},
  doi={10.48550/arXiv.2510.10457},
  year={2026}
}

@article{laurer_less_2022,
  title   = {Less {Annotating}, {More} {Classifying} -- {Addressing} the
             {Data} {Scarcity} {Issue} of {Supervised} {Machine} {Learning}
             with {Deep} {Transfer} {Learning} and {BERT} - {NLI}},
  author  = {Laurer, Moritz and van Atteveldt, Wouter and
             Salleras Casas, Andreu and Welbers, Kasper},
  journal = {Preprint},
  year    = {2022},
  month   = jun,
  url     = {https://osf.io/74b8k}
}

@inproceedings{marcheggiani-perez-beltrachini-2018-deep,
    title = "Deep Graph Convolutional Encoders for Structured Data to Text Generation",
    author = "Marcheggiani, Diego  and
      Perez-Beltrachini, Laura",
    editor = "Krahmer, Emiel  and
      Gatt, Albert  and
      Goudbeek, Martijn",
    booktitle = "Proceedings of the 11th International Conference on Natural Language Generation",
    month = nov,
    year = "2018",
    address = "Tilburg University, The Netherlands",
    publisher = "Association for Computational Linguistics",
    url = "https://aclanthology.org/W18-6501/",
    doi = "10.18653/v1/W18-6501",
    pages = "1--9",
}

@inproceedings{koncel-kedziorski-etal-2019-text,
    title = "{T}ext {G}eneration from {K}nowledge {G}raphs with {G}raph {T}ransformers",
    author = "Koncel-Kedziorski, Rik  and
      Bekal, Dhanush  and
      Luan, Yi  and
      Lapata, Mirella  and
      Hajishirzi, Hannaneh",
    editor = "Burstein, Jill  and
      Doran, Christy  and
      Solorio, Thamar",
    booktitle = "Proceedings of the 2019 Conference of the {N}orth {A}merican Chapter of the {A}ssociation for {C}omputational {L}inguistics: Human Language Technologies, Volume 1 (Long and Short Papers)",
    month = jun,
    year = "2019",
    address = "Minneapolis, Minnesota",
    publisher = "Association for Computational Linguistics",
    url = "https://aclanthology.org/N19-1238/",
    doi = "10.18653/v1/N19-1238",
    pages = "2284--2293",
}

@inproceedings{moryossef-etal-2019-step,
    title = "{S}tep-by-Step: {S}eparating Planning from Realization in Neural Data-to-Text Generation",
    author = "Moryossef, Amit  and
      Goldberg, Yoav  and
      Dagan, Ido",
    editor = "Burstein, Jill  and
      Doran, Christy  and
      Solorio, Thamar",
    booktitle = "Proceedings of the 2019 Conference of the {N}orth {A}merican Chapter of the {A}ssociation for {C}omputational {L}inguistics: Human Language Technologies, Volume 1 (Long and Short Papers)",
    month = jun,
    year = "2019",
    address = "Minneapolis, Minnesota",
    publisher = "Association for Computational Linguistics",
    url = "https://aclanthology.org/N19-1236/",
    doi = "10.18653/v1/N19-1236",
    pages = "2267--2277",
}

@inproceedings{nan-etal-2021-dart,
    title = "{DART}: Open-Domain Structured Data Record to Text Generation",
    author = "Nan, Linyong  and
      Radev, Dragomir  and
      Zhang, Rui  and
      Rau, Amrit  and
      Sivaprasad, Abhinand  and
      Hsieh, Chiachun  and
      Tang, Xiangru  and
      Vyas, Aadit  and
      Verma, Neha  and
      Krishna, Pranav  and
      Liu, Yangxiaokang  and
      Irwanto, Nadia  and
      Pan, Jessica  and
      Rahman, Faiaz  and
      Zaidi, Ahmad  and
      Mutuma, Mutethia  and
      Tarabar, Yasin  and
      Gupta, Ankit  and
      Yu, Tao  and
      Tan, Yi Chern  and
      Lin, Xi Victoria  and
      Xiong, Caiming  and
      Socher, Richard  and
      Rajani, Nazneen Fatema",
    editor = "Toutanova, Kristina  and
      Rumshisky, Anna  and
      Zettlemoyer, Luke  and
      Hakkani-Tur, Dilek  and
      Beltagy, Iz  and
      Bethard, Steven  and
      Cotterell, Ryan  and
      Chakraborty, Tanmoy  and
      Zhou, Yichao",
    booktitle = "Proceedings of the 2021 Conference of the {N}orth {A}merican Chapter of the {A}ssociation for {C}omputational {L}inguistics: Human Language Technologies",
    year = "2021",
    address = "Online",
    publisher = "Association for Computational Linguistics",
    url = "https://aclanthology.org/2021.naacl-main.37/",
    doi = "10.18653/v1/2021.naacl-main.37",
    pages = "432--447",
}

@inproceedings{kasner-dusek-2022-neural,
    title = "Neural Pipeline for Zero-Shot Data-to-Text Generation",
    author = "Kasner, Zden{\v{e}}k  and
      Dusek, Ondrej",
    editor = "Muresan, Smaranda  and
      Nakov, Preslav  and
      Villavicencio, Aline",
    booktitle = "Proceedings of the 60th Annual Meeting of the {A}ssociation for {C}omputational {L}inguistics (Volume 1: Long Papers)",
    month = may,
    year = "2022",
    address = "Dublin, Ireland",
    publisher = "Association for Computational Linguistics",
    url = "https://aclanthology.org/2022.acl-long.271/",
    doi = "10.18653/v1/2022.acl-long.271",
    pages = "3914--3932",
}

@inproceedings{yang-etal-2020-improving-text,
    title = "Improving Text-to-Text Pre-trained Models for the Graph-to-Text Task",
    author = "Yang, Zixiaofan  and
      Einolghozati, Arash  and
      Inan, Hakan  and
      Diedrick, Keith  and
      Fan, Angela  and
      Donmez, Pinar  and
      Gupta, Sonal",
    editor = "Castro Ferreira, Thiago  and
      Gardent, Claire  and
      Ilinykh, Nikolai  and
      van der Lee, Chris  and
      Mille, Simon  and
      Moussallem, Diego  and
      Shimorina, Anastasia",
    booktitle = "Proceedings of the 3rd International Workshop on Natural Language Generation from the Semantic Web ({W}eb{NLG}+)",
    month = "12",
    year = "2020",
    address = "Dublin, Ireland (Virtual)",
    publisher = "Association for Computational Linguistics",
    url = "https://aclanthology.org/2020.webnlg-1.11/",
    pages = "107--116",
}

@inproceedings{ke-etal-2021-jointgt,
    title = "{J}oint{GT}: Graph-Text Joint Representation Learning for Text Generation from Knowledge Graphs",
    author = "Ke, Pei  and
      Ji, Haozhe  and
      Ran, Yu  and
      Cui, Xin  and
      Wang, Liwei  and
      Song, Linfeng  and
      Zhu, Xiaoyan  and
      Huang, Minlie",
    editor = "Zong, Chengqing  and
      Xia, Fei  and
      Li, Wenjie  and
      Navigli, Roberto",
    booktitle = "Findings of the {A}ssociation for {C}omputational {L}inguistics: {ACL}-{IJCNLP} 2021",
    month = aug,
    year = "2021",
    address = "Online",
    publisher = "Association for Computational Linguistics",
    url = "https://aclanthology.org/2021.findings-acl.223/",
    doi = "10.18653/v1/2021.findings-acl.223",
    pages = "2526--2538"
}

@inproceedings{zhao-etal-2023-structure,
    title = "Structure-aware Knowledge Graph-to-text Generation with Planning Selection and Similarity Distinction",
    author = "Zhao, Feng  and
      Zou, Hongzhi  and
      Yan, Cheng",
    editor = "Bouamor, Houda  and
      Pino, Juan  and
      Bali, Kalika",
    booktitle = "Proceedings of the 2023 Conference on Empirical Methods in Natural Language Processing",
    month = dec,
    year = "2023",
    address = "Singapore",
    publisher = "Association for Computational Linguistics",
    url = "https://aclanthology.org/2023.emnlp-main.537/",
    doi = "10.18653/v1/2023.emnlp-main.537",
    pages = "8693--8703",
}

@inproceedings{yuan-farber-2024-grasame,
    title = "{G}ra{SAME}: Injecting Token-Level Structural Information to Pretrained Language Models via Graph-guided Self-Attention Mechanism",
    author = {Yuan, Shuzhou  and
      F{\"a}rber, Michael},
    editor = "Duh, Kevin  and
      Gomez, Helena  and
      Bethard, Steven",
    booktitle = "Findings of the {A}ssociation for {C}omputational {L}inguistics: {NAACL} 2024",
    month = jun,
    year = "2024",
    address = "Mexico City, Mexico",
    publisher = "Association for Computational Linguistics",
    url = "https://aclanthology.org/2024.findings-naacl.58/",
    doi = "10.18653/v1/2024.findings-naacl.58",
    pages = "920--933",
}

@inproceedings{zhao-etal-2024-exploring,
    title = "Exploring the Synergy of Dual-path Encoder and Alignment Module for Better Graph-to-Text Generation",
    author = "Zhao, Tianxin  and
      Liu, Yingxin  and
      Su, Xiangdong  and
      Li, Jiang  and
      Gao, Guanglai",
    editor = "Calzolari, Nicoletta  and
      Kan, Min-Yen  and
      Hoste, Veronique  and
      Lenci, Alessandro  and
      Sakti, Sakriani  and
      Xue, Nianwen",
    booktitle = "Proceedings of the 2024 Joint International Conference on Computational Linguistics, Language Resources and Evaluation ({LREC}-{COLING} 2024)",
    month = may,
    year = "2024",
    address = "Torino, Italia",
    publisher = "ELRA and ICCL",
    url = "https://aclanthology.org/2024.lrec-main.612/",
    pages = "6980--6991",
}

@inproceedings{gardent-etal-2017-creating,
    title = "Creating Training Corpora for {NLG} Micro-Planners",
    author = "Gardent, Claire  and
      Shimorina, Anastasia  and
      Narayan, Shashi  and
      Perez-Beltrachini, Laura",
    editor = "Barzilay, Regina  and
      Kan, Min-Yen",
    booktitle = "Proceedings of the 55th Annual Meeting of the {A}ssociation for {C}omputational {L}inguistics (Volume 1: Long Papers)",
    month = jul,
    year = "2017",
    address = "Vancouver, Canada",
    publisher = "Association for Computational Linguistics",
    url = "https://aclanthology.org/P17-1017/",
    doi = "10.18653/v1/P17-1017",
    pages = "179--188",
}

@inproceedings{castro-ferreira-etal-2020-2020,
    title = "The 2020 Bilingual, Bi-Directional {W}eb{NLG}+ Shared Task: Overview and Evaluation Results ({W}eb{NLG}+ 2020)",
    author = "Castro Ferreira, Thiago  and
      Gardent, Claire  and
      Ilinykh, Nikolai  and
      van der Lee, Chris  and
      Mille, Simon  and
      Moussallem, Diego  and
      Shimorina, Anastasia",
    editor = "Castro Ferreira, Thiago  and
      Gardent, Claire  and
      Ilinykh, Nikolai  and
      van der Lee, Chris  and
      Mille, Simon  and
      Moussallem, Diego  and
      Shimorina, Anastasia",
    booktitle = "Proceedings of the 3rd International Workshop on Natural Language Generation from the Semantic Web ({W}eb{NLG}+)",
    month = "12",
    year = "2020",
    address = "Dublin, Ireland (Virtual)",
    publisher = "Association for Computational Linguistics",
    url = "https://aclanthology.org/2020.webnlg-1.7/",
    pages = "55--76",
}

@inproceedings{mousavi-etal-2024-construction,
    title = "Construction of Paired Knowledge Graph - Text Datasets Informed by Cyclic Evaluation",
    author = "Mousavi, Ali  and
      Zhan, Xin  and
      Bai, He  and
      Shi, Peng  and
      Rekatsinas, Theodoros  and
      Han, Benjamin  and
      Li, Yunyao  and
      Pound, Jeffrey  and
      Susskind, Joshua M.  and
      Schluter, Natalie  and
      Ilyas, Ihab F.  and
      Jaitly, Navdeep",
    editor = "Calzolari, Nicoletta  and
      Kan, Min-Yen  and
      Hoste, Veronique  and
      Lenci, Alessandro  and
      Sakti, Sakriani  and
      Xue, Nianwen",
    booktitle = "Proceedings of the 2024 Joint International Conference on Computational Linguistics, Language Resources and Evaluation ({LREC}-{COLING} 2024)",
    month = may,
    year = "2024",
    address = "Torino, Italia",
    publisher = "ELRA and ICCL",
    url = "https://aclanthology.org/2024.lrec-main.335/",
    pages = "3782--3803",
}

@inproceedings{wang-etal-2021-wikigraphs,
    title = "{W}iki{G}raphs: A {W}ikipedia Text - Knowledge Graph Paired Dataset",
    author = "Wang, Luyu  and
      Li, Yujia  and
      Aslan, Ozlem  and
      Vinyals, Oriol",
    editor = "Panchenko, Alexander  and
      Malliaros, Fragkiskos D.  and
      Logacheva, Varvara  and
      Jana, Abhik  and
      Ustalov, Dmitry  and
      Jansen, Peter",
    booktitle = "Proceedings of the Fifteenth Workshop on Graph-Based Methods for Natural Language Processing ({T}ext{G}raphs-15)",
    month = jun,
    year = "2021",
    address = "Mexico City, Mexico",
    publisher = "Association for Computational Linguistics",
    url = "https://aclanthology.org/2021.textgraphs-1.7/",
    doi = "10.18653/v1/2021.textgraphs-1.7",
    pages = "67--82",
}

@inproceedings{wiseman-etal-2017-challenges,
    title = "Challenges in Data-to-Document Generation",
    author = "Wiseman, Sam  and
      Shieber, Stuart  and
      Rush, Alexander",
    editor = "Palmer, Martha  and
      Hwa, Rebecca  and
      Riedel, Sebastian",
    booktitle = "Proceedings of the 2017 Conference on Empirical Methods in Natural Language Processing",
    month = sep,
    year = "2017",
    address = "Copenhagen, Denmark",
    publisher = "Association for Computational Linguistics",
    url = "https://aclanthology.org/D17-1239/",
    doi = "10.18653/v1/D17-1239",
    pages = "2253--2263",
}

@article{ribeiro-etal-2020-modeling,
    title = "Modeling Global and Local Node Contexts for Text Generation from Knowledge Graphs",
    author = "Ribeiro, Leonardo F. R.  and
      Zhang, Yue  and
      Gardent, Claire  and
      Gurevych, Iryna",
    editor = "Johnson, Mark  and
      Roark, Brian  and
      Nenkova, Ani",
    journal = "Transactions of the Association for Computational Linguistics",
    volume = "8",
    year = "2020",
    address = "Cambridge, MA",
    publisher = "MIT Press",
    url = "https://aclanthology.org/2020.tacl-1.38/",
    doi = "10.1162/tacl_a_00332",
    pages = "589--604",
}

@inproceedings{zhao-etal-2020-bridging,
    title = "Bridging the Structural Gap Between Encoding and Decoding for Data-To-Text Generation",
    author = "Zhao, Chao  and
      Walker, Marilyn  and
      Chaturvedi, Snigdha",
    editor = "Jurafsky, Dan  and
      Chai, Joyce  and
      Schluter, Natalie  and
      Tetreault, Joel",
    booktitle = "Proceedings of the 58th Annual Meeting of the {A}ssociation for {C}omputational {L}inguistics",
    month = jul,
    year = "2020",
    address = "Online",
    publisher = "Association for Computational Linguistics",
    url = "https://aclanthology.org/2020.acl-main.224/",
    doi = "10.18653/v1/2020.acl-main.224",
    pages = "2481--2491",
}

@inproceedings{song-etal-2020-structural,
    title = "Structural Information Preserving for Graph-to-Text Generation",
    author = "Song, Linfeng  and
      Wang, Ante  and
      Su, Jinsong  and
      Zhang, Yue  and
      Xu, Kun  and
      Ge, Yubin  and
      Yu, Dong",
    editor = "Jurafsky, Dan  and
      Chai, Joyce  and
      Schluter, Natalie  and
      Tetreault, Joel",
    booktitle = "Proceedings of the 58th Annual Meeting of the {A}ssociation for {C}omputational {L}inguistics",
    month = jul,
    year = "2020",
    address = "Online",
    publisher = "Association for Computational Linguistics",
    url = "https://aclanthology.org/2020.acl-main.712/",
    doi = "10.18653/v1/2020.acl-main.712",
    pages = "7987--7998",
}

@inproceedings{guo-etal-2020-2,
    title = "${\mathcal{P}^2}$: A Plan-and-Pretrain Approach for Knowledge Graph-to-Text Generation",
    author = "Guo, Qipeng  and
      Jin, Zhijing  and
      Dai, Ning  and
      Qiu, Xipeng  and
      Xue, Xiangyang  and
      Wipf, David  and
      Zhang, Zheng",
    editor = "Castro Ferreira, Thiago  and
      Gardent, Claire  and
      Ilinykh, Nikolai  and
      van der Lee, Chris  and
      Mille, Simon  and
      Moussallem, Diego  and
      Shimorina, Anastasia",
    booktitle = "Proceedings of the 3rd International Workshop on Natural Language Generation from the Semantic Web ({W}eb{NLG}+)",
    month = "12",
    year = "2020",
    address = "Dublin, Ireland (Virtual)",
    publisher = "Association for Computational Linguistics",
    url = "https://aclanthology.org/2020.webnlg-1.10/",
    pages = "100--106",
}

@inproceedings{kertkeidkachorn-takamura-2020-text,
    title = "Text-to-Text Pre-Training Model with Plan Selection for {RDF}-to-Text Generation",
    author = "Kertkeidkachorn, Natthawut  and
      Takamura, Hiroya",
    editor = "Castro Ferreira, Thiago  and
      Gardent, Claire  and
      Ilinykh, Nikolai  and
      van der Lee, Chris  and
      Mille, Simon  and
      Moussallem, Diego  and
      Shimorina, Anastasia",
    booktitle = "Proceedings of the 3rd International Workshop on Natural Language Generation from the Semantic Web ({W}eb{NLG}+)",
    month = "12",
    year = "2020",
    address = "Dublin, Ireland (Virtual)",
    publisher = "Association for Computational Linguistics",
    url = "https://aclanthology.org/2020.webnlg-1.18/",
    pages = "159--166",
}

@inproceedings{liu-etal-2022-syntax,
    title = "Syntax Controlled Knowledge Graph-to-Text Generation with Order and Semantic Consistency",
    author = "Liu, Jin  and
      Fan, Chongfeng  and
      Fengyu, Zhou  and
      Xu, Huijuan",
    editor = "Carpuat, Marine  and
      de Marneffe, Marie-Catherine  and
      Meza Ruiz, Ivan Vladimir",
    booktitle = "Findings of the {A}ssociation for {C}omputational {L}inguistics: {NAACL} 2022",
    month = jul,
    year = "2022",
    address = "Seattle, United States",
    publisher = "Association for Computational Linguistics",
    url = "https://aclanthology.org/2022.findings-naacl.95/",
    doi = "10.18653/v1/2022.findings-naacl.95",
    pages = "1278--1291",
}

@inproceedings{chen-etal-2020-kgpt,
    title = "{KGPT}: Knowledge-Grounded Pre-Training for Data-to-Text Generation",
    author = "Chen, Wenhu  and
      Su, Yu  and
      Yan, Xifeng  and
      Wang, William Yang",
    editor = "Webber, Bonnie  and
      Cohn, Trevor  and
      He, Yulan  and
      Liu, Yang",
    booktitle = "Proceedings of the 2020 Conference on Empirical Methods in Natural Language Processing ({EMNLP})",
    month = nov,
    year = "2020",
    address = "Online",
    publisher = "Association for Computational Linguistics",
    url = "https://aclanthology.org/2020.emnlp-main.697/",
    doi = "10.18653/v1/2020.emnlp-main.697",
    pages = "8635--8648",
}

@inproceedings{hoyle-etal-2021-promoting,
    title = "Promoting Graph Awareness in Linearized Graph-to-Text Generation",
    author = "Hoyle, Alexander  and
      Marasovi{\'c}, Ana  and
      Smith, Noah A.",
    editor = "Zong, Chengqing  and
      Xia, Fei  and
      Li, Wenjie  and
      Navigli, Roberto",
    booktitle = "Findings of the {A}ssociation for {C}omputational {L}inguistics: {ACL}-{IJCNLP} 2021",
    month = aug,
    year = "2021",
    address = "Online",
    publisher = "Association for Computational Linguistics",
    url = "https://aclanthology.org/2021.findings-acl.82/",
    doi = "10.18653/v1/2021.findings-acl.82",
    pages = "944--956"
}

@inproceedings{li-etal-2021-shot-knowledge,
    title = "Few-shot Knowledge Graph-to-Text Generation with Pretrained Language Models",
    author = "Li, Junyi  and
      Tang, Tianyi  and
      Zhao, Wayne Xin  and
      Wei, Zhicheng  and
      Yuan, Nicholas Jing  and
      Wen, Ji-Rong",
    editor = "Zong, Chengqing  and
      Xia, Fei  and
      Li, Wenjie  and
      Navigli, Roberto",
    booktitle = "Findings of the {A}ssociation for {C}omputational {L}inguistics: {ACL}-{IJCNLP} 2021",
    month = aug,
    year = "2021",
    address = "Online",
    publisher = "Association for Computational Linguistics",
    url = "https://aclanthology.org/2021.findings-acl.136/",
    doi = "10.18653/v1/2021.findings-acl.136",
    pages = "1558--1568"
}

@inproceedings{colas-etal-2022-gap,
    title = "{GAP}: A Graph-aware Language Model Framework for Knowledge Graph-to-Text Generation",
    author = "Colas, Anthony  and
      Alvandipour, Mehrdad  and
      Wang, Daisy Zhe",
    editor = "Calzolari, Nicoletta  and
      Huang, Chu-Ren  and
      Kim, Hansaem  and
      Pustejovsky, James  and
      Wanner, Leo  and
      Choi, Key-Sun  and
      Ryu, Pum-Mo  and
      Chen, Hsin-Hsi  and
      Donatelli, Lucia  and
      Ji, Heng  and
      Kurohashi, Sadao  and
      Paggio, Patrizia  and
      Xue, Nianwen  and
      Kim, Seokhwan  and
      Hahm, Younggyun  and
      He, Zhong  and
      Lee, Tony Kyungil  and
      Santus, Enrico  and
      Bond, Francis  and
      Na, Seung-Hoon",
    booktitle = "Proceedings of the 29th International Conference on Computational Linguistics",
    month = oct,
    year = "2022",
    address = "Gyeongju, Republic of Korea",
    publisher = "International Committee on Computational Linguistics",
    url = "https://aclanthology.org/2022.coling-1.506/",
    pages = "5755--5769",
}

@inproceedings{yuan-faerber-2023-evaluating,
    title = "Evaluating Generative Models for Graph-to-Text Generation",
    author = "Yuan, Shuzhou  and
      Faerber, Michael",
    editor = "Mitkov, Ruslan  and
      Angelova, Galia",
    booktitle = "Proceedings of the 14th International Conference on Recent Advances in Natural Language Processing",
    month = sep,
    year = "2023",
    address = "Varna, Bulgaria",
    publisher = "INCOMA Ltd., Shoumen, Bulgaria",
    url = "https://aclanthology.org/2023.ranlp-1.133/",
    pages = "1256--1264",
}

@inproceedings{axelsson-skantze-2023-using,
    title = "Using Large Language Models for Zero-Shot Natural Language Generation from Knowledge Graphs",
    author = "Axelsson, Agnes  and
      Skantze, Gabriel",
    editor = "Gatt, Albert  and
      Gardent, Claire  and
      Cripwell, Liam  and
      Belz, Anya  and
      Borg, Claudia  and
      Erdem, Aykut  and
      Erdem, Erkut",
    booktitle = "Proceedings of the Workshop on Multimodal, Multilingual Natural Language Generation and Multilingual {W}eb{NLG} Challenge ({MM}-{NLG} 2023)",
    month = sep,
    year = "2023",
    address = "Prague, Czech Republic",
    publisher = "Association for Computational Linguistics",
    url = "https://aclanthology.org/2023.mmnlg-1.5/",
    pages = "39--54",
}

@inproceedings{du-etal-2024-bi,
    title = "Bi-Directional Multi-Granularity Generation Framework for Knowledge Graph-to-Text with Large Language Model",
    author = "Du, Haowei  and
      Li, Chen  and
      Zhang, Dinghao  and
      Zhao, Dongyan",
    editor = "Ku, Lun-Wei  and
      Martins, Andre  and
      Srikumar, Vivek",
    booktitle = "Proceedings of the 62nd Annual Meeting of the {A}ssociation for {C}omputational {L}inguistics (Volume 2: Short Papers)",
    month = aug,
    year = "2024",
    address = "Bangkok, Thailand",
    publisher = "Association for Computational Linguistics",
    url = "https://aclanthology.org/2024.acl-short.14/",
    doi = "10.18653/v1/2024.acl-short.14",
    pages = "147--152",
}

@inproceedings{he-etal-2025-evaluating-improving,
    title = "Evaluating and Improving Graph to Text Generation with Large Language Models",
    author = "He, Jie  and
      Yang, Yijun  and
      Long, Wanqiu  and
      Xiong, Deyi  and
      Gutierrez Basulto, Victor  and
      Pan, Jeff Z.",
    editor = "Chiruzzo, Luis  and
      Ritter, Alan  and
      Wang, Lu",
    booktitle = "Proceedings of the 2025 Conference of the Nations of the {A}mericas Chapter of the {A}ssociation for {C}omputational {L}inguistics: Human Language Technologies (Volume 1: Long Papers)",
    month = apr,
    year = "2025",
    address = "Albuquerque, New Mexico",
    publisher = "Association for Computational Linguistics",
    url = "https://aclanthology.org/2025.naacl-long.513/",
    doi = "10.18653/v1/2025.naacl-long.513",
    pages = "10219--10244",
    ISBN = "979-8-89176-189-6",
}

@inproceedings{dhingra-etal-2019-handling,
    title = "Handling Divergent Reference Texts when Evaluating Table-to-Text Generation",
    author = "Dhingra, Bhuwan  and
      Faruqui, Manaal  and
      Parikh, Ankur  and
      Chang, Ming-Wei  and
      Das, Dipanjan  and
      Cohen, William",
    editor = "Korhonen, Anna  and
      Traum, David  and
      M{\`a}rquez, Llu{\'i}s",
    booktitle = "Proceedings of the 57th Annual Meeting of the {A}ssociation for {C}omputational {L}inguistics",
    month = jul,
    year = "2019",
    address = "Florence, Italy",
    publisher = "Association for Computational Linguistics",
    url = "https://aclanthology.org/P19-1483/",
    doi = "10.18653/v1/P19-1483",
    pages = "4884--4895",
}

@inproceedings{dusek-kasner-2020-evaluating,
    title = "Evaluating Semantic Accuracy of Data-to-Text Generation with Natural Language Inference",
    author = "Du{\v{s}}ek, Ond{\v{r}}ej  and
      Kasner, Zden{\v{e}}k",
    editor = "Davis, Brian  and
      Graham, Yvette  and
      Kelleher, John  and
      Sripada, Yaji",
    booktitle = "Proceedings of the 13th International Conference on Natural Language Generation",
    month = dec,
    year = "2020",
    address = "Dublin, Ireland",
    publisher = "Association for Computational Linguistics",
    url = "https://aclanthology.org/2020.inlg-1.19/",
    doi = "10.18653/v1/2020.inlg-1.19",
    pages = "131--137",
}

@inproceedings{thomson-reiter-2020-gold,
    title = "A Gold Standard Methodology for Evaluating Accuracy in Data-To-Text Systems",
    author = "Thomson, Craig  and
      Reiter, Ehud",
    editor = "Davis, Brian  and
      Graham, Yvette  and
      Kelleher, John  and
      Sripada, Yaji",
    booktitle = "Proceedings of the 13th International Conference on Natural Language Generation",
    month = dec,
    year = "2020",
    address = "Dublin, Ireland",
    publisher = "Association for Computational Linguistics",
    url = "https://aclanthology.org/2020.inlg-1.22/",
    doi = "10.18653/v1/2020.inlg-1.22",
    pages = "158--168",
}

@inproceedings{iarosh-etal-2025-reducing,
    title = "On Reducing Factual Hallucinations in Graph-to-Text Generation Using Large Language Models",
    author = "Iarosh, Dmitrii  and
      Panchenko, Alexander  and
      Salnikov, Mikhail",
    editor = "Gesese, Genet Asefa  and
      Sack, Harald  and
      Paulheim, Heiko  and
      Merono-Penuela, Albert  and
      Chen, Lihu",
    booktitle = "Proceedings of the Workshop on Generative {AI} and Knowledge Graphs ({G}en{AIK})",
    month = jan,
    year = "2025",
    address = "Abu Dhabi, UAE",
    publisher = "International Committee on Computational Linguistics",
    url = "https://aclanthology.org/2025.genaik-1.5/",
    pages = "43--53",
}

@inproceedings{agarwal-etal-2021-knowledge,
    title = "Knowledge Graph Based Synthetic Corpus Generation for Knowledge-Enhanced Language Model Pre-training",
    author = "Agarwal, Oshin  and
      Ge, Heming  and
      Shakeri, Siamak  and
      Al-Rfou, Rami",
    editor = "Toutanova, Kristina  and
      Rumshisky, Anna  and
      Zettlemoyer, Luke  and
      Hakkani-Tur, Dilek  and
      Beltagy, Iz  and
      Bethard, Steven  and
      Cotterell, Ryan  and
      Chakraborty, Tanmoy  and
      Zhou, Yichao",
    booktitle = "Proceedings of the 2021 Conference of the {N}orth {A}merican Chapter of the {A}ssociation for {C}omputational {L}inguistics: Human Language Technologies",
    month = jun,
    year = "2021",
    address = "Online",
    publisher = "Association for Computational Linguistics",
    url = "https://aclanthology.org/2021.naacl-main.278/",
    doi = "10.18653/v1/2021.naacl-main.278",
    pages = "3554--3565",
}

@inproceedings{elsahar-etal-2018-rex,
    title = "{T}-{RE}x: A Large Scale Alignment of Natural Language with Knowledge Base Triples",
    author = "Elsahar, Hady  and
      Vougiouklis, Pavlos  and
      Remaci, Arslen  and
      Gravier, Christophe  and
      Hare, Jonathon  and
      Laforest, Frederique  and
      Simperl, Elena",
    editor = "Calzolari, Nicoletta  and
      Choukri, Khalid  and
      Cieri, Christopher  and
      Declerck, Thierry  and
      Goggi, Sara  and
      Hasida, Koiti  and
      Isahara, Hitoshi  and
      Maegaard, Bente  and
      Mariani, Joseph  and
      Mazo, H{\'e}l{\`e}ne  and
      Moreno, Asuncion  and
      Odijk, Jan  and
      Piperidis, Stelios  and
      Tokunaga, Takenobu",
    booktitle = "Proceedings of the Eleventh International Conference on Language Resources and Evaluation ({LREC} 2018)",
    month = may,
    year = "2018",
    address = "Miyazaki, Japan",
    publisher = "European Language Resources Association (ELRA)",
    url = "https://aclanthology.org/L18-1544/"
}

@inproceedings{chepurova-etal-2026-wikontic,
    title = "Wikontic: Constructing {W}ikidata-Aligned, Ontology-Aware Knowledge Graphs with Large Language Models",
    author = "Chepurova, Alla  and
      Bulatov, Aydar  and
      Burtsev, Mikhail  and
      Kuratov, Yuri",
    editor = "Demberg, Vera  and
      Inui, Kentaro  and
      Marquez, Llu{\'i}s",
    booktitle = "Proceedings of the 19th Conference of the {E}uropean Chapter of the {A}ssociation for {C}omputational {L}inguistics (Volume 1: Long Papers)",
    month = mar,
    year = "2026",
    address = "Rabat, Morocco",
    publisher = "Association for Computational Linguistics",
    url = "https://aclanthology.org/2026.eacl-long.388/",
    doi = "10.18653/v1/2026.eacl-long.388",
    pages = "8304--8319",
    ISBN = "979-8-89176-380-7",
}

@inproceedings{zhang-etal-2023-factspotter,
    title = "{F}act{S}potter: Evaluating the Factual Faithfulness of Graph-to-Text Generation",
    author = "Zhang, Kun  and
      Balalau, Oana  and
      Manolescu, Ioana",
    editor = "Bouamor, Houda  and
      Pino, Juan  and
      Bali, Kalika",
    booktitle = "Findings of the {A}ssociation for {C}omputational {L}inguistics: {EMNLP} 2023",
    month = dec,
    year = "2023",
    address = "Singapore",
    publisher = "Association for Computational Linguistics",
    url = "https://aclanthology.org/2023.findings-emnlp.672/",
    doi = "10.18653/v1/2023.findings-emnlp.672",
    pages = "10025--10042",
}

@article{freitag-etal-2022-high,
    title = "High Quality Rather than High Model Probability: Minimum {B}ayes Risk Decoding with Neural Metrics",
    author = "Freitag, Markus  and
      Grangier, David  and
      Tan, Qijun  and
      Liang, Bowen",
    editor = "Roark, Brian  and
      Nenkova, Ani",
    journal = "Transactions of the Association for Computational Linguistics",
    volume = "10",
    year = "2022",
    address = "Cambridge, MA",
    publisher = "MIT Press",
    url = "https://aclanthology.org/2022.tacl-1.47/",
    doi = "10.1162/tacl_a_00491",
    pages = "811--825",
}

@inproceedings{li-xiong-2025-towards,
    title = "Towards Optimal Evaluation Efficiency for Large Language Models",
    author = "Li, Guohong  and
      Xiong, Deyi",
    editor = "Christodoulopoulos, Christos  and
      Chakraborty, Tanmoy  and
      Rose, Carolyn  and
      Peng, Violet",
    booktitle = "Proceedings of the 2025 Conference on Empirical Methods in Natural Language Processing",
    month = nov,
    year = "2025",
    address = "Suzhou, China",
    publisher = "Association for Computational Linguistics",
    url = "https://aclanthology.org/2025.emnlp-main.716/",
    doi = "10.18653/v1/2025.emnlp-main.716",
    pages = "14176--14183",
    ISBN = "979-8-89176-332-6",
}

@inproceedings{papineni-etal-2002-bleu,
    title = "{B}leu: a Method for Automatic Evaluation of Machine Translation",
    author = "Papineni, Kishore  and
      Roukos, Salim  and
      Ward, Todd  and
      Zhu, Wei-Jing",
    editor = "Isabelle, Pierre  and
      Charniak, Eugene  and
      Lin, Dekang",
    booktitle = "Proceedings of the 40th Annual Meeting of the {A}ssociation for {C}omputational {L}inguistics",
    month = jul,
    year = "2002",
    address = "Philadelphia, Pennsylvania, USA",
    publisher = "Association for Computational Linguistics",
    url = "https://aclanthology.org/P02-1040/",
    doi = "10.3115/1073083.1073135",
    pages = "311--318"
}

@inproceedings{sellam-etal-2020-bleurt,
    title = "{BLEURT}: Learning Robust Metrics for Text Generation",
    author = "Sellam, Thibault  and
      Das, Dipanjan  and
      Parikh, Ankur",
    editor = "Jurafsky, Dan  and
      Chai, Joyce  and
      Schluter, Natalie  and
      Tetreault, Joel",
    booktitle = "Proceedings of the 58th Annual Meeting of the {A}ssociation for {C}omputational {L}inguistics",
    month = jul,
    year = "2020",
    address = "Online",
    publisher = "Association for Computational Linguistics",
    url = "https://aclanthology.org/2020.acl-main.704/",
    doi = "10.18653/v1/2020.acl-main.704",
    pages = "7881--7892",
}

@inproceedings{zha-etal-2023-alignscore,
    title = "{A}lign{S}core: Evaluating Factual Consistency with A Unified Alignment Function",
    author = "Zha, Yuheng  and
      Yang, Yichi  and
      Li, Ruichen  and
      Hu, Zhiting",
    editor = "Rogers, Anna  and
      Boyd-Graber, Jordan  and
      Okazaki, Naoaki",
    booktitle = "Proceedings of the 61st Annual Meeting of the {A}ssociation for {C}omputational {L}inguistics (Volume 1: Long Papers)",
    month = jul,
    year = "2023",
    address = "Toronto, Canada",
    publisher = "Association for Computational Linguistics",
    url = "https://aclanthology.org/2023.acl-long.634/",
    doi = "10.18653/v1/2023.acl-long.634",
    pages = "11328--11348",
}

@inproceedings{colas2021eventnarrative,
  title={Event{N}arrative: {A} Large-scale Event-centric Dataset for Knowledge Graph-to-Text Generation},
  author={Colas, Anthony and Sadeghian, Ali and Wang, Yue and Wang, Daisy Zhe},
  booktitle={Thirty-fifth Conference on Neural Information Processing Systems Datasets and Benchmarks Track (Round 1)},
  doi={https://doi.org/10.48550/arXiv.2111.00276},
  year={2021}
}

@inproceedings{bollacker2008freebase,
  title={Freebase: a collaboratively created graph database for structuring human knowledge},
  author={Bollacker, Kurt and Evans, Colin and Paritosh, Praveen and Sturge, Tim and Taylor, Jamie},
  booktitle={Proceedings of the 2008 ACM SIGMOD international conference on Management of data},
  pages={1247--1250},
  doi={10.1145/1376616.137674},
  year={2008}
}

@inproceedings{puduppully2019planning,
  author    = {Puduppully, Ratish and Dong, Li
               and Lapata, Mirella},
  title     = {Data-to-Text Generation with Content
               Selection and Planning},
  booktitle = {Proceedings of the AAAI Conference
               on Artificial Intelligence},
  volume    = {33},
  number    = {01},
  pages     = {6908--6915},
  year      = {2019},
  doi       = {10.1609/aaai.v33i01.33016908}
}

@article{vrandecic2014wikidata,
  author  = {Vrande{\v{c}}i{\'c}, Denny
             and Kr{\"o}tzsch, Markus},
  title   = {{Wikidata}: A Free Collaborative
             Knowledgebase},
  journal = {Communications of the ACM},
  volume  = {57},
  number  = {10},
  pages   = {78--85},
  year    = {2014},
  doi     = {10.1145/2629489}
}

@inproceedings{auer2007dbpedia,
  author    = {Auer, S{\"o}ren and Bizer, Christian
               and Kobilarov, Georgi
               and Lehmann, Jens
               and Cyganiak, Richard
               and Ives, Zachary},
  title     = {{DBpedia}: A Nucleus for a Web
               of Open Data},
  booktitle = {The Semantic Web},
  series    = {Lecture Notes in Computer Science},
  volume    = {4825},
  pages     = {722--735},
  publisher = {Springer},
  year      = {2007},
  doi       = {10.1007/978-3-540-76298-0_52}
}

@inproceedings{dettmers2023qlora,
  author    = {Dettmers, Tim and Pagnoni, Artidoro
               and Holtzman, Ari
               and Zettlemoyer, Luke},
  title     = {{QLoRA}: Efficient Finetuning
               of Quantized {LLMs}},
  booktitle = {Advances in Neural Information
               Processing Systems},
  volume    = {36},
  year      = {2023}
}

@misc{qwen3.5,
  title  = {{Qwen3.5}: Towards Native Multimodal Agents},
  author = {{Qwen Team}},
  month  = {February},
  year   = {2026},
  url    = {https://qwen.ai/blog?id=qwen3.5}
}

@article{llama2024herd,
  author  = {Grattafiori, Aaron and Dubey, Abhimanyu
             and Jauhri, Abhinav and others},
  title   = {The {Llama 3} Herd of Models},
  journal = {arXiv preprint arXiv:2407.21783},
  year    = {2024},
  url     = {https://arxiv.org/abs/2407.21783}
}

@misc{meta2024llama33,
  author       = {{Meta}},
  title        = {{Llama-3.3-70B-Instruct}},
  year         = {2024},
  howpublished = {Model card},
  url          = {https://huggingface.co/meta-llama/Llama-3.3-70B-Instruct}
}

@misc{openai2025gpt51,
  author       = {{OpenAI}},
  title        = {Introducing {GPT-5.1} for Developers},
  year         = {2025},
  month        = nov,
  howpublished = {Technical documentation},
  url          = {https://openai.com/index/gpt-5-1-for-developers/}
}

@inproceedings{wang2023selfconsistency2,
  title={Self-Consistency Improves Chain of Thought Reasoning in Language Models},
  author={Xuezhi Wang and Jason Wei and Dale Schuurmans and Quoc V Le and Ed H. Chi and Sharan Narang and Aakanksha Chowdhery and Denny Zhou},
  booktitle={The Eleventh International Conference on Learning Representations},
  year={2023},
  url={https://openreview.net/forum?id=1PL1NIMMrw}
}

@inproceedings{filippova-2020-controlled,
    title = "Controlled Hallucinations: Learning to Generate Faithfully from Noisy Data",
    author = "Filippova, Katja",
    editor = "Cohn, Trevor  and
      He, Yulan  and
      Liu, Yang",
    booktitle = "Findings of the {A}ssociation for {C}omputational {L}inguistics: {EMNLP} 2020",
    month = nov,
    year = "2020",
    address = "Online",
    publisher = "Association for Computational Linguistics",
    url = "https://aclanthology.org/2020.findings-emnlp.76/",
    doi = "10.18653/v1/2020.findings-emnlp.76",
    pages = "864--870",
}

@inproceedings{min-etal-2023-factscore,
    title = "{FA}ct{S}core: Fine-grained Atomic Evaluation of Factual Precision in Long Form Text Generation",
    author = "Min, Sewon  and
      Krishna, Kalpesh  and
      Lyu, Xinxi  and
      Lewis, Mike  and
      Yih, Wen-tau  and
      Koh, Pang  and
      Iyyer, Mohit  and
      Zettlemoyer, Luke  and
      Hajishirzi, Hannaneh",
    editor = "Bouamor, Houda  and
      Pino, Juan  and
      Bali, Kalika",
    booktitle = "Proceedings of the 2023 Conference on Empirical Methods in Natural Language Processing",
    month = dec,
    year = "2023",
    address = "Singapore",
    publisher = "Association for Computational Linguistics",
    url = "https://aclanthology.org/2023.emnlp-main.741/",
    doi = "10.18653/v1/2023.emnlp-main.741",
    pages = "12076--12100",
}

@inproceedings{martinez-etal-2025-semantic,
    title = "Semantic Evaluation of Multilingual Data-to-Text Generation via {NLI} Fine-Tuning: Precision, Recall and {F}1 scores",
    author = "Martinez, William Soto  and
      Parmentier, Yannick  and
      Gardent, Claire",
    editor = "Che, Wanxiang  and
      Nabende, Joyce  and
      Shutova, Ekaterina  and
      Pilehvar, Mohammad Taher",
    booktitle = "Findings of the {A}ssociation for {C}omputational {L}inguistics: {ACL} 2025",
    month = jul,
    year = "2025",
    address = "Vienna, Austria",
    publisher = "Association for Computational Linguistics",
    url = "https://aclanthology.org/2025.findings-acl.542/",
    doi = "10.18653/v1/2025.findings-acl.542",
    pages = "10407--10427",
    ISBN = "979-8-89176-256-5",
}

\EOD

\end{document}